\documentclass{article}

\usepackage{iclr2027_conference,times}

\usepackage{amsmath,amsfonts,bm}

\def\eqref#1{equation~\ref{#1}}
\def\Eqref#1{Equation~\ref{#1}}
\def\ShortEqref#1{Eq.~\ref{#1}}

\def\1{\bm{1}}

\DeclareMathAlphabet{\mathsfit}{\encodingdefault}{\sfdefault}{m}{sl}
\SetMathAlphabet{\mathsfit}{bold}{\encodingdefault}{\sfdefault}{bx}{n}

\usepackage{hyperref}
\usepackage{url}
\usepackage{algorithm}
\usepackage{algpseudocode}
\usepackage{booktabs}
\usepackage{graphicx}
\usepackage{amssymb}
\usepackage{booktabs}
\usepackage{graphicx}
\usepackage{wrapfig}

\title{Kalman Posterior Sampling with Diffusion\\ Priors and Simulation-Based Likelihoods}

\author{Gérôme Andry\\
University of Liège\\
\texttt{gandry@uliege.be} \\
\And
Thomas Savary\\
University of Liège\\
\texttt{tsavary@uliege.be} \\
\And
François Rozet \\
University of Liège\\
\texttt{francois.rozet@uliege.be}
\And 
Gilles Louppe\\
University of Liège\\
\texttt{g.louppe@uliege.be}
}

\newcommand{\bb}[1]{\mathbb{#1}}

\iclrfinalcopy

\begin{document}
\maketitle

\begin{abstract}

In science, measurements are often modeled by stochastic numerical simulators whose randomness is non-Gaussian and whose likelihood and gradients are rarely available. Diffusion posterior sampling usually assumes all three, which rules these simulators out. We introduce Kalman Posterior Sampling (KPS), a sampler in which the diffusion prior and a statistical linearization of the likelihood defined by the simulator enter a common Kalman update through their moments, using simulations alone or gradients when the simulator is differentiable. An inner Gibbs loop keeps the iterates consistent with the diffusion process, preventing errors from accumulating across steps. On latent fluid dynamics and scientific inverse problem benchmarks, KPS outperforms state-of-the-art samplers in accuracy with as few as 16 particles, delivers close-to-calibrated uncertainty, and captures multimodal posteriors even from black-box simulators.
\end{abstract}

\section{Introduction} \label{section: introduction}
In many scientific problems, quantities of interest, such as the state of a physical system or model parameters, are only accessible indirectly through observations. This is, for example, the case in meteorology, where temperature profiles are observed from satellite radiance measurements \citep{SatelliteTemperature, AIFS-DOP}. The problem to solve, commonly referred to as \textit{inverse problem}, therefore consists of recovering the quantity of interest solely from observations. 

However, observations often provide only partial information about the quantity of interest, leaving multiple solutions consistent with the same observation \citep{IllPosedInverseProblems}. This naturally leads to a Bayesian formulation of inverse problems: given a prior distribution $p(x)$ over the quantity of interest and an observation $y$ of the latter, we seek to sample from the posterior distribution $p(x \mid y)$, that is, the distribution of plausible solutions given the observation \citep{BayesianInverseProblems}. This task, known as \textit{posterior sampling}, provides a probabilistic formulation of inverse problems.

Traditionally, the prior distribution $p(x)$ is modeled using simple parametric distributions \citep{ImageRestorationChouzenoux}, but recent work has increasingly turned to diffusion-based generative models \citep{SongDiffusion, DDPM}. Indeed, these models have proven to be powerful tools for learning high-dimensional distributions from data \citep{SDXL}, and various algorithms have consequently been proposed to adapt them for inverse problems without further training  \citep{DPS, TDS}. Motivated by these advances, we propose a method for adapting such models to scientific inverse problems, where a flexible formulation (Section \ref{section: problem statement}) is desirable to cover a broad range of problems across scientific domains \citep{InverseBench, SBI}.

\subsection{Problem Statement} \label{section: problem statement}
Given an observation $y \in \bb{R}^d$ and a prior distribution $p(x)$ over the variable of interest $x \in \bb{R}^n$, the goal is to sample from the posterior distribution $p(x \mid y)$. We assume access to a trained diffusion model (Section \ref{section: diffusion models}) that samples from $p(x)$, as well as a forward operator $\mathcal{A}$ modeling the relationship between the observation and the quantity of interest
\begin{align} \label{eq:forward_model}
    y = \mathcal{A}(x,\eta), \qquad \eta \sim p(\eta),
\end{align}
where $\eta \in \bb{R}^{m}$ is a stochastic term capturing sources of uncertainty, such as measurement errors. This general relationship encompasses simpler formulations commonly found in the posterior sampling literature, such as the additive Gaussian model \citep{DPS, EnKG}
\begin{equation} \label{eq:linear_Gaussian_likelihood}
    y = \mathcal{A}(x) + \eta, \qquad \eta \sim \mathcal{N}(0, \Sigma_y),
\end{equation}
but also covers more complex scientific problems, such as black-hole imaging \citep{InverseBench} and simulation-based inference applications \citep{SBI-FR}. In particular, since the likelihood induced by the general formulation of \Eqref{eq:forward_model} and defined as
\begin{equation} \label{eq:general_likelihood}
    p(y \mid x) = \int_{\bb{R}^{m}}\delta \bigl (y - \mathcal{A}(x,\eta) \bigr ) p(\eta) \, \mathrm{d}\eta
\end{equation}
is intractable without simplifying assumptions on $\mathcal{A}$, it covers likelihood-free scientific problems.

\subsection{Contributions} \label{section: contribution}
We propose Kalman Posterior Sampling (KPS), a posterior sampling algorithm for trained diffusion priors (Section~\ref{section: diffusion models}). Unlike existing methods (Section~\ref{section: related work}), KPS does not require access to the likelihood and, in its hybrid variant, also requires no gradients (Section~\ref{section: method}). Using posterior-level metrics \citep{MIRA,TARP}, we show that KPS matches or improves upon existing samplers on a latent diffusion problem. On InverseBench, KPS-Gradient is close to calibrated, while KPS-Hybrid is under-dispersed but improves as the ensemble size increases (Section \ref{section: experiments}).


\section{Diffusion priors} \label{section: diffusion models}
The primary purpose of diffusion models \citep{DDPM}, also known as score-based generative models \citep{SongDiffusion}, is to generate plausible data from a distribution $p(x)$ of interest. Formally, adapting the formulation of \citet{SongDiffusion} and the notation of \citet{MMPS}, samples $x \in \bb{R}^{n}$ from $p(x)$ are progressively perturbed through a diffusion process expressed as a stochastic differential equation (SDE)
\begin{equation} \label{eq:forward_diffusion_process}
    \mathrm{d}x_{t} = f_{t}x_{t} \mathrm{d}t + g_{t} \mathrm{d}w_{t},
\end{equation}
where $f_{t} \in \mathbb{R}$ is the drift coefficient, $g_{t} \in \mathbb{R}_{+}$ the diffusion coefficient, $w_{t} \in \mathbb{R}^{n}$ a standard Wiener process, and $x_{t} \in \mathbb{R}^{n}$ the perturbed sample at time $t \in [0,1]$. Because the SDE is linear, the perturbation kernel from $x$ to $x_{t}$ is Gaussian and takes the form
\begin{equation} \label{eq:transition_kernel_diffusion}
    p(x_{t} \mid x) = \mathcal{N}(x_{t} \mid \alpha_{t}x, \Sigma_{t}),
\end{equation}
where $\alpha_{t}$ and $\Sigma_{t} = \sigma_{t}^{2}I$ are derived from $f_{t}$ and $g_{t}$ \citep{DiffusionPrinciples}. Crucially, the forward SDE of \Eqref{eq:forward_diffusion_process} has an associated family of reverse SDEs \citep{SDE}
\begin{equation} \label{eq:generative_SDE}
       \mathrm{d}x_{t} = \left[ f_{t}x_{t} - \frac{1 + \lambda^{2}}{2}\, g_{t}^{2} \nabla_{\!x_{t}} \log p_{t}(x_{t}) \right] \mathrm{d}t + \lambda\, g_{t}\, \mathrm{d}w_{t},
\end{equation}
where $\lambda$ is a parameter controlling stochasticity. In simpler words, we can draw noise samples from $p(x_{1}) \approx \mathcal{N}(0, \Sigma_{1})$ and gradually remove the noise to obtain samples from $p(x)$ by simulating ~\Eqref{eq:generative_SDE} from $t=1$ to $t=0$ using an appropriate discretization scheme \cite{Exponential_solver}.

In practice, the score $\nabla_{\!x_{t}} \log p(x_{t})$ in \Eqref{eq:generative_SDE} is unknown, but can be approximated by a neural network $d_{\theta}$ called denoiser and trained by minimizing
\label{eq:diffusion_training}
    $\mathbb{E}_{x,t,x_{t}} \left [ w_t \lVert x - d_{\theta}(t, x_{t}) \rVert_{2}^{2} \right]$,
whose optimum $\mathbb{E}[x \mid x_{t}]$ is linked to the score through the first order Tweedie's formula \citep{Tweedie} as
\begin{equation} \label{eq:first_order_Tweedie}
    \nabla_{\!x_{t}} \log p (x_{t}) = \Sigma_{t}^{-1}(\alpha_{t} \mathbb{E}[x \mid x_{t}] - x_{t}).
\end{equation}
Similar formulations have also been proposed, including flow matching \citep{FlowMatching} and stochastic interpolants \citep{StochasticInterpolants}. However, when the reference distribution $p(x_1)$ is Gaussian, these formulations are theoretically equivalent, so what follows applies to them as well.


\section{Related Work} \label{section: related work}
As discussed in Section \ref{section: introduction}, several algorithms have been proposed to solve inverse problems using trained diffusion priors. However, most of them were developed for the additive Gaussian model of \Eqref{eq:linear_Gaussian_likelihood}, and do not directly extend to complex scientific problems with non-differentiable forward operator or intractable likelihoods. These methods, which serve as baselines in our experiments (Section \ref{section: experiments}), are summarized in Table \ref{tab:method_comparison} along with their degree of flexibility. The main ideas behind these algorithms are also discussed below, with a more complete description in Appendix \ref{appendice:baselines}.

\paragraph{Guidance-based methods} Replacing the score of the prior in \Eqref{eq:generative_SDE} with the score of the posterior yields samples from the target posterior distribution $p(x \mid y)$ \citep{SongDiffusion}. This score is unknown a priori, but can be decomposed using Bayes' rule as 
\begin{equation} \label{eq:posterior_score_bayes}
    \nabla_{x_{t}} \log p_{t}(x_{t} \mid y) =  \underbrace{\nabla_{x_{t}} \log p_{t}(x_{t})}_{\mathrm{prior~score}} + \underbrace{\nabla_{x_{t}} \log p(y \mid x_{t})}_{\mathrm{likelihood~score}}.
\end{equation}
The prior score is available from the trained model, leaving the likelihood score to be estimated. However, this score is intractable in practice because the likelihood $p(y \mid x_{t})$ involves integrating over the denoising posterior $p(x \mid x_{t})$:
\begin{equation} \label{eq:likelihood_intractable}
    p(y \mid x_{t}) = \int p(y \mid x)  p(x \mid x_{t}) \, \mathrm{d}x = \bb{E}_{x \sim p(x \mid x_{t})} \left [ p(y \mid x )\right].
\end{equation}
Existing approaches address this issue by introducing an approximation of $p(x \mid x_{t})$ \citep{DPS, MMPS}, which provides a tractable estimate of $p(y \mid x_{t})$ and allows the likelihood score to be computed by automatic differentiation. Recent methods based on flow maps \citep{DiamondMaps, MFM-GF} instead approximate the expectation in \Eqref{eq:likelihood_intractable} by Monte Carlo, using a stochastic map that generates samples from $p(x \mid x_{t})$ in a single function evaluation.

\paragraph{Sequential Monte-Carlo} Sequential Monte Carlo (SMC) methods \citep{TDS, FPS} propagate particles using an approximate posterior score. Particles are then weighted and resampled to correct the mismatch between the resulting and the true marginal distributions. While asymptotically exact, these methods scale poorly with the dimensionality of the observations.

\paragraph{Variable splitting} Methods such as DAPS \citep{DAPS}, PnP-DM \citep{PnP-DM}, and Blade \citep{BLADE} split the posterior inference into two separate steps. One step samples the prior distribution 
while the other step enforces consistency with the observation through Langevin dynamics. The two steps are repeated successively, progressively moving toward the target posterior. 

\paragraph{Ensemble Kalman} In the spirit of ensemble Kalman inversion \citep{EKI}, EnKG \citep{EnKG} estimates the likelihood score from denoised particles pushed through the forward model, which removes the need for gradients but targets a MAP-like solution. Its follow-up  Blade \citep{BLADE} targets the full posterior by incorporating the same statistical linearization into a split Gibbs sampler. The likelihood step consists of several small Langevin updates conditioned on the ensemble covariance. These careful moves are well suited for strongly nonlinear operators but require many forward model evaluations, a tuned step size, and an observation covariance tuned for calibration. KPS shares the statistical linearization but uses it in a single closed-form Kalman update of $p(x \mid x_t)$, whose local prior covariance comes from the denoiser and whose step is set by the Kalman gain, at the cost of a linear solve. Thus, KPS only queries the simulator once per particle and update, and estimates $\Sigma_y$ from the same pairs as the statistical linearization, thereby avoiding additional tuning for calibration. 


\begin{table}[!h]
\centering
\caption{Samplers used as baselines in the experiments (Section~\ref{section: latent diffusion}). Columns indicate whether each method is designed to handle nonlinear forward models, operate without gradients, avoid explicit likelihood evaluations, and target the full posterior rather than a MAP-like estimate.}
\label{tab:method_comparison}
\vspace{0.25em}
\begin{tabular}{lcccc}
\toprule
Method 
& Posterior
& Non-linear
& Gradient-free
& Likelihood-free \\

\midrule

DPS \citep{DPS}
& $\times$
& $\checkmark$
& $\times$
& $\times$ \\

MMPS \citep{MMPS}
& $\checkmark$
& $\checkmark$
& $\times$
& $\times$ \\

DAPS \citep{DAPS}
& $\checkmark$
& $\checkmark$
& $\times$
& $\times$ \\

PnP-DM \citep{PnP-DM}
& $\checkmark$
& $\checkmark$
& $\times$
& $\times$ \\

EnKG \citep{EnKG}
& $\times$
& $\checkmark$
& $\checkmark$
& $\times$ \\

TDS \citep{TDS}
& $\checkmark$
& $\checkmark$
& $\times$
& $\times$ \\

BLADE \citep{BLADE}
& $\checkmark$
& $\checkmark$
& $\checkmark$
& $\times$ \\

\midrule

KPS-Gradient (ours, Algorithm \ref{alg:KPS})
& $\checkmark$
& $\checkmark$
& $\times$
& $\checkmark$ \\

KPS-Hybrid (ours, Algorithm \ref{alg:KPS})
& $\checkmark$
& $\checkmark$
& $\checkmark$
& $\checkmark$ \\

\bottomrule

\end{tabular}
\end{table}

\section{Method} \label{section: method}

\begin{figure}[h]
    \centering    \includegraphics[width=\linewidth]{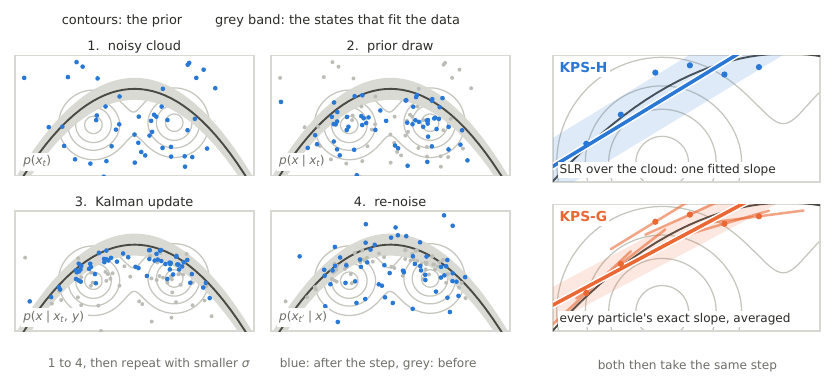}
    \vfill
    \caption{One noise level of KPS on a 2D example. Contours show the prior $p(x)$, and the black curve with its grey band shows the states consistent with the observation, where $p(y \mid x)$ has mass. Left: dots are particles, in blue after each step and in grey before. Noisy particles $x_t$ (1) are denoised into draws from $p(x \mid x_t)$ (2), moved toward the band by the Kalman update of Equation~\ref{eq:ensemble_update} (3), and re-noised using the forward kernel or diffusion bridge to transition to the next sweep or noise level (4). Right: the band seen by the update, linearized through $A$, which is fitted once over the ensemble (KPS-H) or computed from each particle's Jacobian (KPS-G).}
    \label{fig:method}
\end{figure}

Our method (Figure~\ref{fig:method}), named Kalman Posterior Sampling (KPS), rests on three observations: (i) sampling a diffusion model conditionally on $y$ reduces to sampling a single conditional distribution $p(x_{k-1} \mid x_{k}, y)$ at each noise level (Section~\ref{section: annealed}),
(ii) a Gaussian surrogate of this conditional can be estimated from simulated pairs (Section~\ref{section: correction}), and (iii) because the resulting correction acts on the clean variable only, it must be followed by a step restoring consistency with the noisy one (\S\ref{section: gibbs}).

\subsection{Annealed posterior sampling} \label{section: annealed}

Sampling a diffusion model amounts to reversing the forward process of \Eqref{eq:forward_diffusion_process}, which in practice is discretized over a schedule $0 = t_0 < t_1 < \dots < t_T = 1$. Writing $x_k \triangleq x_{t_k}$, so that $x_0 = x$, multiplying the resulting reverse Markov chain by $p(y \mid x)/p(y)$ and telescoping the ratio along it (Appendix~\ref{appendice:annealed}) yields
\begin{equation} \label{eq:annealed_chain}
   p(x \mid y) \approx \int p(x_T) \prod_{k=1}^{T} p(x_{k-1} \mid x_k, y) \, \mathrm{d}x_{1:T},
\end{equation}
where $p(x_T) \approx \mathcal{N}(0, \Sigma_1)$ stands in for $p(x_T \mid y)$, the observation carrying almost no information at the highest noise level. Posterior sampling therefore requires only the ability to sample the transitions $p(x_{k-1} \mid x_k, y)$. Since $y$ is conditionally independent of $x_{k-1}$ given $x$, these factor as
\begin{equation} \label{eq:transition_decomposition}
   p(x_{k-1} \mid x_k, y) = \int p(x \mid x_k, y) \, p(x_{k-1} \mid x_k, x) \, \mathrm{d}x,
\end{equation}
where a bridge $p(x_{k-1} \mid x_k, x)$ can be analytically defined by the kernel in \Eqref{eq:transition_kernel_diffusion} \citep{DiffusionPrinciples}, so a draw from the transition can be obtained by sampling the local posterior $p(x \mid x_k, y)$ and pushing it through the bridge. This composition contributes no error of its own, and the whole complexity therefore lies in approximating
\begin{equation} \label{eq:inner_target}
    p(x \mid x_{k}, y) \propto p(x \mid x_{k}) \, p(y \mid x) ,
\end{equation}
whose two factors are exactly what the problem provides, the first through the generative model and the second through the forward model of \Eqref{eq:forward_model}. Neither can be evaluated, but both can be sampled.

\subsection{Correcting for the observation} \label{section: correction}

We approximate the prior factor as
\begin{equation} \label{eq:surrogate_prior}
    p(x \mid x_t) \approx \mathcal{N}(x \mid \mu_t, V_t) ,
\end{equation}
a common approximation in posterior sampling methods \citep{MMPS, DAPS}, with $\mu_t = \bb{E}[x \mid x_t]$ and $V_t = \alpha_t^{-1}\sigma_t^{2}\nabla_{x_t}^{\top}\bb{E}[x \mid x_t]$ following Tweedie's formulas as detailed in Appendix~\ref{appendice:prior_moments}. It is accurate at low noise, where $p(x \mid x_t)$ concentrates around its mean, and crude at high noise, where it approaches the possibly multimodal prior. Since each particle is updated from its own anchor, multimodality is carried by the cloud, a mixture of local Gaussians, rather than by each local posterior. The likelihood is approximated as an affine Gaussian model
\begin{equation} \label{eq:surrogate_likelihood}
    p(y \mid x) \approx \mathcal{N}(y \mid A x + b, \Sigma_y).
\end{equation}

Fitted once over the whole cloud, whose particles are denoised from different anchors $x_t^{(i)}$, this surrogate is identified from the moments $(\mu_x, \mu_y, C_{xx}, C_{yx}, C_{yy})$ of the $(x,y)$ pairs (Appendix~\ref{appendice:surrogate}) as
\begin{equation} \label{eq:slr}
    A = C_{yx} C_{xx}^{\dagger}, \qquad
    b = \mu_y - A \mu_x , \qquad
    \Sigma_y = C_{yy} - A C_{xx} A^\top ,
\end{equation}
a construction known as the statistical linear regression (SLR). It assumes nothing about the noise $\eta$ of \Eqref{eq:forward_model}. The surrogate matches the first two moments of the joint, whatever their origin, and $\Sigma_y$ absorbs both the noise of the simulator and the residual of the affine fit. Keeping only two moments is nonetheless an assumption. \Eqref{eq:slr} is the best affine fit over the cloud whatever its shape, but using it as a likelihood treats the joint of $(x, y)$ as Gaussian, which holds only for a Gaussian cloud pushed through an affine simulator with Gaussian noise. Otherwise, the surrogate misses the curvature of the simulator and the shape of its noise, and the update inherits this error.

Combining this shared likelihood with the local prior of \Eqref{eq:surrogate_prior} and conditioning on $y$ gives, for each particle,
\begin{equation} \label{eq:kalman}
    p(x \mid x_t, y) \approx \mathcal{N}\!\left(
    \mu_t + K (y - A\mu_t - b), \; (I - KA) V_t \right), \qquad
    K = V_t A^\top (\Sigma_y + A V_t A^\top)^{-1} .
\end{equation}
We call the resulting sampler Kalman Posterior Sampling (KPS), since the observation enters through the Kalman update \ref{eq:kalman}, applied once per noise level of \Eqref{eq:annealed_chain}, rather than through a score-based guidance term. \Eqref{eq:kalman} is never explicitly formed. Instead we draw an ensemble $x^{(i)} \sim p(x \mid x_t^{(i)})$, simulate one observation per particle through \Eqref{eq:forward_model}, fit the surrogate on the resulting pairs, and move each particle from its own position,
\begin{equation} \label{eq:ensemble_update}
    x^{(i)+} = x^{(i)} + K^{(i)} \left( y - y^{(i)} \right) ,
\end{equation}
which admits the moments of \Eqref{eq:kalman} (Appendix~\ref{appendice:ensemble}). Querying the stochastic simulator directly makes the innovation carry a draw of the observation noise, so no perturbation or inflation is needed. Only draws from $p(y \mid x)$ are used, so the update applies to non-linear, non-differentiable and black-box forward models.

It remains to estimate the coefficients matrix $A$ and the observation covariance $\Sigma_y$. KPS-Hybrid (KPS-H) takes the empirical moments of the pairs $\{x^{(i)}, y^{(i)}\}$, fitted once on the whole ensemble, each particle contributing a single pair, so $A$ has rank at most $N - 1$. KPS-Gradient (KPS-G) instead uses the Jacobian of the forward model,
\begin{equation} \label{eq:stein}
    A = \mathbb{E}\!\left[ \nabla_x \mathcal{A}(x, \eta) \right]
      \approx \frac{1}{N}\sum_{i=1}^{N} \nabla_x \mathcal{A}(x^{(i)}, \eta^{(i)}) ,
\end{equation}

which by Stein's lemma are the same coefficients $A$ when the cloud is Gaussian, and which is full rank whatever the ensemble size. This is an assumption distinct from \Eqref{eq:surrogate_prior}. Each $p(x \mid x_t^{(i)})$ is Gaussian, but their mixture over anchors might not be. So the two slopes differ in general and coincide whatever the cloud, up to the rank of the ensemble, only for an affine simulator.

In practice, the average slope enters through Jacobian-vector products applied per particle, which costs $N$ products per particle. For speed concern, we retain only each particle's own term, $A^{(i)} = \nabla_x \mathcal{A}(x^{(i)}, \eta^{(i)})$ as in \citet{MMPS}. This remains an unbiased estimate of \Eqref{eq:stein} at one product per particle, local to that particle rather than shared across the ensemble. The observation covariance is estimated the same way in both variants and from the pairs alone. The identity in \Eqref{eq:slr} holds only at the least-squares $A$, which neither of ours is, so we take $\Sigma_y = \sigma_y^{2}I$ from a two-fold held-out residual on the pairs, at no extra simulator cost (Appendix~\ref{appendice:sigma_estimation}), rather than tuning it for calibration \citep{BLADE}. Table~\ref{tab:method_comparison} summarizes what each variant requires.

\subsection{Restoring forward consistency} \label{section: gibbs}

The update of Section~\ref{section: correction} enforces consistency between $x$ and the observation, but it is approximate and acts on $x$ alone, so the pair $(x, x_t)$ it leaves behind is no longer a plausible realization of the forward process of \Eqref{eq:forward_diffusion_process}. Since \Eqref{eq:annealed_chain} assumes $x_t \sim p(x_t \mid y)$ at every level, this mismatch is passed to the next transition and accumulates along the chain. Rather than moving directly to the next level, we therefore alternate, at fixed $t$, between
\begin{equation} \label{eq:gibbs_sweep}
    x \sim p(x \mid x_t, y) \quad \text{and} \quad x_t \sim p(x_t \mid x, y) = p(x_t\mid x) ,
\end{equation}
the second block being available in closed form from \Eqref{eq:transition_kernel_diffusion} since $x_t$ is conditionally independent of $y$ given $x$. This is a two-block Gibbs sampler on $p(x, x_t \mid y)$ and leaves $p(x_t \mid y)$ invariant (Appendix~\ref{appendice:gibbs}). It is the likelihood analogue of the corrector of PPR \citep{PPR}, who re-noise through the forward kernel to sample under hard constraints and show that the exact kernel has the target marginal as its unique stationary distribution. It also lets the chain move between modes, which the unimodal update \Eqref{eq:kalman} cannot do on its own, and improves the update itself, since re-noising from a corrected $x$ yields an $x_t$ that already carries $y$, so the surrogate is fitted where the posterior has mass rather than where the prior does.

Related schemes approximate the inner conditional with Langevin dynamics \citep{DAPS, PnP-DM} or, under hard constraints, with a projection through the denoiser \citep{PPR}. For such approximate correctors, it is shown in PPR that the error splits into a mixing term that decays with the number of sweeps and the bias of the inner approximation. The loop therefore does not remove the bias of the update at a given level and its role is to prevent per-level errors from accumulating (Appendix~\ref{appendice:gibbs}).

\subsection{Kalman Posterior Sampling} \label{section: algorithm}

Algorithm~\ref{alg:KPS} runs \Eqref{eq:annealed_chain} in parallel on $N$ particles, which, as in \cite{EnKG}, make the surrogate estimable and couple only through it. Each call to UPDATE costs $N$ denoiser solves and $N$ simulations, for $M\times T$ calls in total. Appendix~\ref{app:cost} compares this budget with the baselines. The gains $K^{(i)}$ are never assembled explicitly. For KPS-H, the factored $A$ and isotropic $\Sigma_y$ reduce \Eqref{eq:kalman} to an $r\times r$ solve, and for KPS-G the system is solved with a matrix-free GMRES implementation \citep{GMRES}, since $V_t$ is estimated from the Jacobian of a learned denoiser which is not constrained to be symmetric nor positive definite (Appendix~\ref{appendice:lowrank}).

\begin{figure}[h!]
\centering
\begin{minipage}[t]{0.48\textwidth}
\begin{algorithm}[H]
\caption{Kalman Posterior Sampling} \label{alg:KPS}
\begin{algorithmic}[1]
    \Require $y$, schedule $\{t_k\}_{k=0}^{T}$, sweeps $M$
    \State $x_{T}^{(i)} \sim \mathcal{N}(0, \sigma_T^{2} I)$
    \For{$k = T, \dots, 1$}
        \For{$m = 1, \dots, M$}
            \State $\{x^{(i)}\} \gets \textsc{Update}(\{x_{k}^{(i)}\}, y)$
            \If{$m < M$}
                \State $x_{k}^{(i)} \sim p(x_{k} \mid x^{(i)})$
            \Else
                \State $x_{k-1}^{(i)} \sim p(x_{k-1} \mid x^{(i)}, x^{(i)}_{k})$
            \EndIf
        \EndFor
    \EndFor
    \State \Return $\{x^{(i)}\}$
\end{algorithmic}
\end{algorithm}
\end{minipage}\hfill
\begin{minipage}[t]{0.48\textwidth}
\begin{algorithm}[H]
\caption{\textsc{Update}$(\{x_t^{(i)}\}, y)$} \label{alg:update}
\begin{algorithmic}[1]
    \Require ensemble size $N$, rank $r$
    \State $x^{(i)} \sim p(x \mid x_t^{(i)})$ \Comment{\ShortEqref{eq:generative_SDE}}
    \State $y^{(i)} \gets \mathcal{A}(x^{(i)}, \eta^{(i)})$ \Comment{\ShortEqref{eq:forward_model}}
    \State $A \gets$ rank-$r$ regression, or averaged Jacobian
    \State $\sigma_y^{2} \gets$ two-fold held-out residual
    \State $K^{(i)} \gets V_t^{(i)} A^\top (A V_t^{(i)} A^\top + \sigma_y^{2} I)^{-1}$
    \State $x^{(i)} \gets x^{(i)} + K^{(i)}(y - y^{(i)})$
    \State \Return $\{x^{(i)}\}$
\end{algorithmic}
\end{algorithm}
\end{minipage}
\end{figure}


\section{Experiments} \label{section: experiments}

\subsection{Latent diffusion model} \label{section: latent diffusion}
\begin{figure}[h]
    \centering
\includegraphics[width=\linewidth]{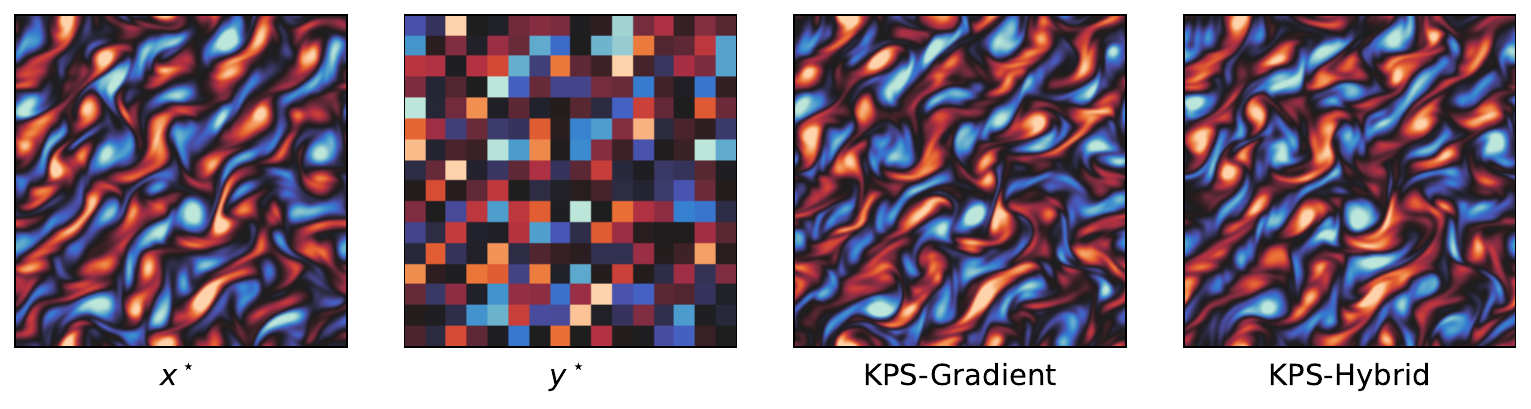}
\vspace{-7mm}
\caption{Latent diffusion task. A reference state $x^\star$ drawn from the latent prior and decoded, its block-averaged noisy observation $y^\star$, and one decoded posterior sample from each KPS variant.}
    \label{fig:example_latent_KPS}
\end{figure}

To facilitate comparison with the baselines introduced in Section \ref{section: related work}, we first consider a scientific problem for which the observation model follows the additive Gaussian formulation of \Eqref{eq:linear_Gaussian_likelihood}. Inspired by the 3D-Var data assimilation problem in meteorology \citep{3DVar}, we consider a two-dimensional incompressible fluid governed by the Navier–Stokes equation with random forcing on the torus $\mathbb{T}^{2} = [0, 2\pi]^{2}$ \citep{ProbabilisticForecastingSI}, and aim to reconstruct its state at a given time from a sparse and noisy observation. More precisely, the observation is obtained by averaging the  $256 \times 256$ state of the fluid over $16\times16$ pixel blocks and adding independent Gaussian noise with a standard deviation of $\sqrt{0.1}$. An example of a fluid state and its associated observation is shown in Figure \ref{fig:example_latent_KPS}.

To introduce a more complex and non-linear forward model, we learn the prior not directly in the pixel space, but in a compressed latent space. Following \citet{LOLA}, we train a convolutional autoencoder with a compression factor of 32, mapping the $256 \times 256$ fluid state to a $32\times 8 \times 8$ latent representation. The variable of interest is therefore the latent variable $z$ and, since it must first be passed through the decoder before applying the coarsening, the operator becomes non-linear:
\begin{equation} \label{eq:obs_operator_latent}
    y = \text{Coarsening}\left ( \text{Decoder}(z) \right) + \eta,\quad \eta \sim \mathcal{N}(0,0.1I).
\end{equation}

Using a diffusion model trained in this latent space (Section \ref{section: diffusion models}), we construct $50$ reference triplets ($z^{\ast}, x^{\ast}, y^{\ast})$ by sampling $z^{\ast}$ according to \Eqref{eq:generative_SDE}, decoding it into the pixel space, and applying the coarsening operator. For each reference triplet and each method in Table~\ref{tab:method_comparison}, we then generate 64 posterior samples, resulting in $50 \times 64 = 3200$ samples per method. Non-ensemble methods (DPS, MMPS, DAPS, PnP-DM) draw them independently, whereas ensemble methods (EnKG, TDS, BLADE, KPS) run with 2048 particles from which 64 are subsampled. KPS-Gradient runs with 64 particles only, since its slope is full rank whatever the ensemble size.
These samples are used to compute standard metrics for posterior sampling, together with MIRA \citep{MIRA}, a recent score designed to compare posterior sampling methods (see Appendix \ref{appendice:metrics} for further details on the metrics used in our experiments). The resulting metrics are reported in Figure \ref{fig:latent_metrics}.

\newsavebox{\tablebox}
\begin{figure}[h]
  \centering
  \sbox{\tablebox}{%
    \footnotesize
    \setlength{\tabcolsep}{4pt}
    \begin{tabular}{lccc}
      \toprule
      Method & Skill $\downarrow$ & SSR $\to 1$ & CRPS $\downarrow$ \\
      \midrule
      DPS    & $0.25 \pm 0.04$ & $0.87 \pm 0.10$ & $286 \pm 55$ \\
      MMPS   & $\underline{0.24} \pm 0.04$ & $ 0.92 \pm 0.10$ & $275 \pm 50$ \\
      DAPS   & $0.31 \pm 0.05$ & $\mathbf{1.04} \pm 0.14$ & $358 \pm 56$ \\
      PnP-DM & $0.33 \pm 0.05$ & $0.10 \pm 0.01$ & $507 \pm 76$ \\
      EnKG   & $0.25 \pm 0.03$ & $0.84 \pm 0.07$ & $289 \pm 40$ \\
      TDS    & $0.32 \pm 0.05$ & $0.60 \pm 0.12$ & $396 \pm 75$ \\
      Blade & $0.31 \pm 0.13$ & $0.38 \pm 0.09$ & $425 \pm 214$     \\
      KPS-G  & $\mathbf{0.23} \pm 0.03$ & $1.07 \pm 0.10$ & $\mathbf{265} \pm 39$ \\
      KPS-H  & $\mathbf{0.23} \pm 0.03$ & $\underline{0.95} \pm 0.09$ & $\underline{267} \pm 36$ \\
      \bottomrule
    \end{tabular}%
  }
  \makebox[\textwidth][c]{%
  \scalebox{1}{%
    \makebox[\textwidth][c]{%
      \usebox{\tablebox}%
      \hfill
      \raisebox{-.5\height}{%
        \includegraphics[
          width=\dimexpr\textwidth-\wd\tablebox-1em\relax
        ]{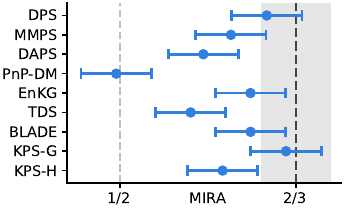}%
      }%
    }%
  }%
}
  
  \caption{Skill, spread-to-skill ratio (SSR), continuous ranked probability score (CRPS) and MIRA score \citep{MIRA} for the methods introduced in Section \ref{section: related work} on the latent diffusion problem.}
  \label{fig:latent_metrics}
\end{figure}

Although designed for harder observation models, KPS is the best method on all three metrics in this setting (Figure~\ref{fig:latent_metrics}). Both variants reach the lowest skill and CRPS, KPS-Gradient with 32 times fewer particles than the other ensemble methods. KPS-Hybrid also ties with DAPS for the SSR closest to one. KPS-Gradient's MIRA score is also within uncertainty of the calibrated value $2/3$ whereas KPS-Hybrid is slightly under-dispersed.
The samples (Figure~\ref{fig:example_latent_KPS} and Appendix~\ref{appendice:latent-galleries}) show that KPS reproduces realistic vortical structures, whereas PnP-DM samples are over-smoothed. DAPS samples show high-frequency artifacts, and TDS is under-dispersed, likely from weight degeneracy in this 2048-dimensional latent
space. BLADE is under-dispersed and varies strongly across instances. As observed in Appendix~\ref{appendice:latent-galleries}, on some it is on par with the best methods (Figures~\ref{fig:latent-gallery-3} and \ref{fig:latent-gallery-8}), on others it misses the target without diverging (Figures~\ref{fig:latent-gallery-9} and \ref{fig:latent-gallery-10}). This suggests a sensitivity to its effective observation noise $\tilde\sigma_y$, which \citet{BLADE} identify as its most important hyperparameter for calibration.

\subsection{InverseBench} \label{section: inverse bench}

InverseBench \citep{InverseBench} collects inverse problems whose forward models are the solvers used in the corresponding fields rather than synthetic degradations, which makes it a realistic testbed for the setting of Section~\ref{section: problem statement}. We use three of its tasks, each relaxing a different assumption. \textbf{Linear inverse scattering} recovers a $128 \times 128$ permittivity map from 20 transmitters and 360 receivers, with a linear differentiable forward model and additive Gaussian noise, the setting the baselines were designed for. \textbf{Navier--Stokes} recovers a vorticity field from a later snapshot, through a non-linear PDE solver whose gradients exist but require differentiating a full trajectory, which is unaffordable here. \textbf{Black-hole imaging} recovers a $64 \times 64$ image from interferometric visibilities, non-linear and with noise that is non-Gaussian in image space. See \citet{InverseBench} for the specifications and Appendix~\ref{appendice:ibench-setup} for our configurations.

\begin{table}[H]
  \centering
  \caption{Mean accuracy and calibration on InverseBench for each task. We report benchmark metrics along with additional calibration metrics for our methods. Baselines are the two best published results, obtained with an explicit likelihood: RED-diff and DDNM (inverse scattering), DPS and PnP-DM (black-hole imaging), EnKG at $N = 2048$ and DPG (Navier-Stokes). Reported BLADE results are from the main version (most calibrated) with $N = 512$. The full tables can be found in Appendix~\ref{appendice:ibench-bench}.}
  \vspace{0.25em}
  \small
\setlength{\tabcolsep}{2pt}
\begin{tabular}{@{}l@{\hspace{7pt}}rrr@{\hspace{7pt}}rrr@{\hspace{7pt}}rrr@{}}
\toprule
& \multicolumn{3}{c}{Inverse scattering} & \multicolumn{3}{c}{Black-hole imaging} & \multicolumn{3}{c}{Navier--Stokes} \\
\cmidrule(lr){2-4}\cmidrule(lr){5-7}\cmidrule(lr){8-10}
Method & \shortstack{PSNR\\$\uparrow$} & \shortstack{CRPS\\$\downarrow$} & \shortstack{SSR\\ $\to 1$} & \shortstack{blur\\PSNR $\uparrow$} & \shortstack{CRPS\\$\downarrow$} & \shortstack{SSR\\ $\to 1$} & \shortstack{rel.\\$L_2$ $\downarrow$} & \shortstack{CRPS\\$\downarrow$} & \shortstack{SSR\\ $\to 1$} \\
\midrule
Best published & 36.6 & -- & -- & 32.9 & -- & -- & 0.120 & -- & -- \\
2nd published & 36.4 & -- & -- & 32.9 & -- & -- & 0.325 & -- & -- \\
BLADE ($N{=}512$) & -- & -- & -- & 36.8 & -- & -- & \textbf{0.110} & \textbf{0.216} & \textbf{0.96} \\
\midrule
KPS-G ($N{=}16$) & \textbf{39.5} & \textbf{0.003} & \textbf{0.80} & 36.3 & \textbf{0.018} & 0.96 & -- & -- & -- \\
KPS-H ($N{=}512$) & 21.6 & 0.032 & 0.53 & \textbf{36.9} & 0.020 & 0.64 & 0.313 & 1.073 & 0.25 \\

KPS-G ($N$=16), \texttt{eht}  & -- & -- & -- & 34.7 & 0.020 & \textbf{0.97} & -- & -- & -- \\
KPS-H ($N$=512), \texttt{eht} & -- & -- & -- & 34.8 & 0.021 & 0.51 & -- & -- & -- \\
\bottomrule
\end{tabular}
  \label{tab:ibench-main}
\end{table}

KPS-Gradient exceeds the InverseBench baselines in point accuracy on both tasks where gradient is available (Table~\ref{tab:ibench-main}). KPS-Hybrid trails on inverse scattering, follow closely its gradient counterpart on black-hole imaging, and is on par with DPG on Navier–Stokes where BLADE dominates. These comparisons are indicative only, since the baselines evaluate an explicit clean likelihood operator while KPS only queries the simulator. On black-hole imaging, we also run both variants under the \texttt{eht} noise model of the published baselines, where KPS-Gradient takes its Jacobian from \texttt{vis\_thermal} and is thus misspecified (Appendix~\ref{app:noise_model}). Both still exceed the InverseBench baselines and trail BLADE by a smaller margin than on Navier-Stokes, BLADE reporting no calibration metrics on this task. More importantly, a reconstruction scored against one truth says nothing about whether the remaining uncertainty is right, and \cite{MIRA} find that methods doing well on InverseBench point-wise accuracy are not calibrated.

\begin{figure}[h]
    \centering
    \includegraphics[width=\linewidth]{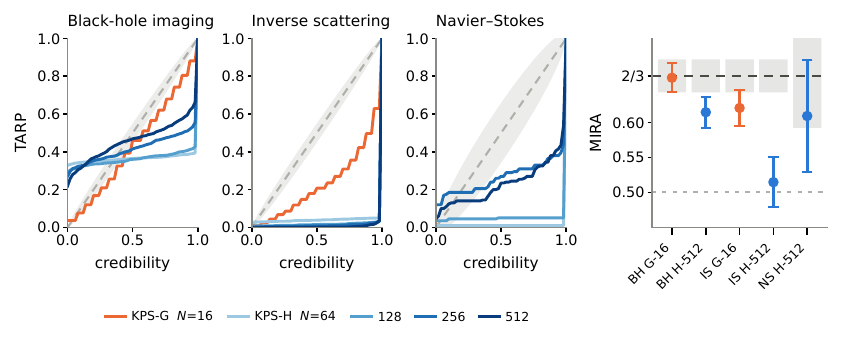}
    \vfill
    \caption{Calibration on InverseBench. Left: TARP is the expected coverage against credibility level. The diagonal is exact calibration, curves below it are over-confident. Right: MIRA, where $2/3$ is calibrated and $1/2$ uninformative. BH, IS, and NS are the three tasks. G-16 is KPS-Gradient at $N = 16$, H-512 is KPS-Hybrid at $N = 512$. Navier-Stokes is Hybrid only, its gradients being unaffordable.}
    \label{fig:ibench-calibration}
\end{figure}

We therefore score in Figure \ref{fig:ibench-calibration} our posterior estimation with TARP and MIRA \citep{TARP, MIRA}, which scale to these dimensions and need no tractable likelihood. Appendix~\ref{appendice:ibench-metrics} adds spread, skill, CRPS and coverage, which are easier to read but weaker. KPS-Gradient is the better calibrated variant, close to calibrated on black-hole imaging, robust to misspecification, and mildly over-confident on inverse scattering, while KPS-Hybrid is under-dispersed and improves with $N$.

\begin{figure}[h]
    \centering
    \includegraphics[width=\linewidth]{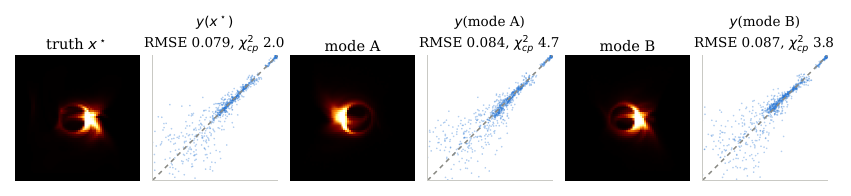}
    \vfill
    \caption{Two distinct images from one KPS-Hybrid ensemble on black-hole imaging, next to the truth. Each scatter plot compares visibilities re-simulated from the state to its left with the true conditioning observation. Both modes fit the data with an error close to that of the truth, so $y$ alone cannot separate them.}
    \label{fig:bkh-modes}
\end{figure}

Aggregate scores also hide the shape of the posterior. Black-hole imaging is ill-posed enough that distinct images reproduce the same visibilities, and Figure~\ref{fig:bkh-modes} shows two such modes from one run. A sampler concentrating on either would score well on point accuracy while generating the wrong set of possible states. Neither accuracy nor calibration asks whether the samples, pushed back through the simulator, reproduce the observation they were conditioned on. This check needs no ground truth and costs one additional simulation per sample. In Appendix~\ref{appendice:ibench-ppc}, KPS-Gradient is close to calibrated in observation space at $N = 16$ and KPS-Hybrid approaches it as $N$ grows. We suggest this evaluation as a default for posterior sampling rather than a diagnostic specific to KPS.

\section{Discussion}

\paragraph{Choosing a variant.} The two variants trade simulator access for ensemble size. When differentiating through the simulator is affordable, KPS-Gradient is the safer choice. With only $N=16$ particles, it gave our best point accuracy and calibration, at the cost of derivatives that dominate wall time. Otherwise, as for Navier-Stokes, KPS-Hybrid needs only simulations, but its low-rank surrogate calls for hundreds of particles, remains under-dispersed at the tested sizes, and occasionally diverges (Table~\ref{tab:ibench-bh}). Simulators with cheaply differentiable parts could combine both linearizations. The slope of KPS-Hybrid has rank at most $\min(r, N-1)$, with $r = 32$ fixed across InverseBench tasks in this paper, which confines its correction to few directions as the state grows. The method would definitely benefit from a clear ablation on its budget and regularization knobs. Especially, framing the whole task as a Bayesian problem on the likelihood would motivate the regularization tricks which can be interpreted as prior knowledge.

\paragraph{Relation to BLADE.} The two methods resolve the same trade-off differently. The small preconditioned steps of BLADE are likely more robust when the linear surrogate is far from the forward model, which may explain its advantage on Navier--Stokes, at the cost of tuning and many likelihood evaluations. KPS takes a single, fully defined step, which needs no tuning but inherits the error of the surrogate when the latter is poor. We see the two as complementary. BLADE could query the simulator instead of the clean operator, estimate $\Sigma_y$ from the held-out residual of the regression, or use Jacobian slopes, which on InverseBench let KPS-Gradient match or exceed KPS-Hybrid with 16 particles instead of 512. Conversely, KPS could relinearize within a noise level, as in the iterated updates discussed below.

\paragraph{Scoring the posterior.} Accuracy against a single truth rewards samplers that collapse onto one plausible solution \citep{MIRA}. We therefore advocate posterior level scores such as TARP and MIRA, together with the posterior predictive check of Appendix~\ref{appendice:ibench-ppc}, which needs no ground truth. With a single pair $(x^\star, y^\star)$ per instance, however, calibration is only assessed across instances, never against the posterior of a given observation. Benchmarks with reference posteriors \citep{PostBench,StatBench} make this conditional check possible and are a natural next testbed.

\paragraph{Limitations and extensions.} KPS is approximate by design. A closed-form Kalman update requires a Gaussian local prior and a linear-Gaussian likelihood, and we chose the most general surrogate satisfying both when nothing is known about $p(y \mid x)$. When more is known, tailored surrogates can do better. The Gibbs loop keeps per-level errors from accumulating but does not remove the bias of this surrogate, which grows with the non-linearity of the simulator and likely contributes to the under-dispersion of KPS-Hybrid and the closure-phase misfit on black-hole imaging. Relaxing these assumptions is the natural next step, and the ensemble Kalman literature offers many remedies such as localization and inflation for rank-deficient ensembles \citep{SEnKF, MCF}, iterated updates that relinearize at a fixed noise level \citep{IEnKS}, and Gaussian mixture for multimodal prior or likelihood. Such a mixture of linear-Gaussian likelihoods fitted on the simulated pairs would keep a closed-form update per component, at the cost of more simulations and a number of components to choose. Drawing $p(x \mid x_t)$ with stochastic flow maps \citep{DiamondMaps, MFM-GF, StrongStochasticFlowMaps} would also reduce the cost of each update. Asymptotically exact samplers such as TDS \citep{TDS} avoid this bias, but they need a likelihood density, which a simulator does not provide. However, using the built surrogate as a weight proposal might potentially help improving the estimation further, combining particles update towards posterior and re-weighting from the surrogate.


\paragraph{Conclusion.} Scientific forward models are stochastic simulators rather than closed-form likelihoods. KPS couples a diffusion prior to such simulators through a Kalman update that needs only simulations and gradients when available, and yields accurate posteriors on realistic inverse problems, close to calibrated when gradients are affordable. We hope that scoring the posterior, not only the reconstruction, becomes standard practice for simulator-based posterior sampling.

\newpage
\section*{AI use statement}

In this work, we used generative AI tools to assist with implementing methods: from our own implementation, they helped restyle the code, write a more efficient batched implementation of the ensemble, and adapt it to the InverseBench tasks. We have not used them to develop the theoretical framework, formulate mathematical claims or write their proofs, propose hypotheses, design the method or experiments, generate synthetic datasets (the reference data of Section~\ref{section: latent diffusion} are sampled from diffusion models we trained ourselves), clean or reformat datasets, or interpret results. Translation and qualitative data analysis are not applicable to this work. Additionally, we used generative AI tools for tasks with recommended disclosure: to write and adjust the plotting code used to render figures, and to edit the paper for readability, namely shortening passages, rephrasing, suggesting structure, and correcting grammar. During the rebuttal, we also used them to draft revisions of the main text from our own notes. These tools were not used to produce new scientific content or to develop any part of the method. We have reviewed all AI-assisted work: the authors checked every edited passage to ensure that it preserves the intended meaning and technical content, verified that the AI-assisted code reproduces the results of our original implementation, and all figures display results from our own experiments. We take responsibility for the final content of this work, including text, claims or artifacts produced with the aid of generative AI.




\bibliography{iclr2027_conference}

@misc{AIFS-DOP,
    title={AIFS-DOP: End-to-End Medium-Range Weather Prediction from Observations Alone with Machine Learning}, 
    author={Ewan Pinnington and Peter Lean and Mihai Alexe and Eulalie Boucher and Simon Lang and Patrick Laloyaux and Gert Mertes and Tomas Kral and Patricia de Rosnay and Matthew Chantry and Anthony McNally},
    year={2026},
    eprint={2606.19093},
    archivePrefix={arXiv},
    primaryClass={physics.ao-ph},
    url={https://arxiv.org/abs/2606.19093}, 
}

@Article{SatelliteTemperature,
    AUTHOR={Bouillon, M. and Safieddine, S. and Whitburn, S. and Clarisse, L. and Aires, F. and Pellet, V. and Lezeaux, O. and Scott, N. A. and Doutriaux-Boucher, M. and Clerbaux, C.},
    TITLE={Time evolution of temperature profiles retrieved from 13 years of infrared atmospheric sounding interferometer (IASI) data using an artificial neural network},
    JOURNAL={Atmospheric Measurement Techniques},
    VOLUME={15},
    YEAR={2022},
    NUMBER={6},
    PAGES={1779--1793},
    URL={https://amt.copernicus.org/articles/15/1779/2022/},
    DOI={10.5194/amt-15-1779-2022}
}

@Inbook{IllPosedInverseProblems,
    author="Baumeister, Johann",
    title="Ill-posed problems",
    bookTitle="Stable Solution of Inverse Problems",
    year="1987",
    publisher="Vieweg+Teubner Verlag",
    address="Wiesbaden",
    pages="16--26",
    isbn="978-3-322-83967-1",
    doi="10.1007/978-3-322-83967-1_2",
    url="https://doi.org/10.1007/978-3-322-83967-1_2"
}

@Inbook{BayesianInverseProblems,
    author="Dashti, Masoumeh
    and Stuart, Andrew M.",
    editor="Ghanem, Roger
    and Higdon, David
    and Owhadi, Houman",
    title="The Bayesian Approach to Inverse Problems",
    bookTitle="Handbook of Uncertainty Quantification",
    year="2017",
    publisher="Springer International Publishing",
    address="Cham",
    pages="311--428",
    doi="10.1007/978-3-319-12385-1_7",
    url="https://doi.org/10.1007/978-3-319-12385-1_7"
}

@article{ImageRestorationChouzenoux,
  author={Yosra Marnissi and Yuling Zheng and Emilie Chouzenoux and Jean{-}Christophe Pesquet},
  title={A Variational Bayesian Approach for Image Restoration - Application to Image Deblurring With Poisson-Gaussian Noise},
  journal={{IEEE} Trans. Computational Imaging},
  volume={3},
  number={4},
  pages={722--737},
  year={2017},
  url={https://doi.org/10.1109/TCI.2017.2700203},
  doi={10.1109/TCI.2017.2700203},
  bibsource={dblp computer science bibliography, https://dblp.org}
}

@inproceedings{SongDiffusion,
    title={Score-Based Generative Modeling through Stochastic Differential Equations},
    author={Yang Song and Jascha Sohl-Dickstein and Diederik P Kingma and Abhishek Kumar and Stefano Ermon and Ben Poole},
    booktitle={International Conference on Learning Representations},
    year={2021},
    url={https://openreview.net/forum?id=PxTIG12RRHS}
}

@article{StochasticInterpolants,
    author  = {Michael Albergo and Nicholas M. Boffi and Eric Vanden-Eijnden},
    title   = {Stochastic Interpolants: A Unifying Framework for Flows and Diffusions},
    journal = {Journal of Machine Learning Research},
    year    = {2025},
    volume  = {26},
    number  = {209},
    pages   = {1--80},
    url     = {http://jmlr.org/papers/v26/23-1605.html}
}

@inproceedings{SDXL,
    title={{SDXL}: Improving Latent Diffusion Models for High-Resolution Image Synthesis},
    author={Dustin Podell and Zion English and Kyle Lacey and Andreas Blattmann and Tim Dockhorn and Jonas M{\"u}ller and Joe Penna and Robin Rombach},
    booktitle={The Twelfth International Conference on Learning Representations},
    year={2024},
    url={https://openreview.net/forum?id=di52zR8xgf}
}

@inproceedings{InverseBench,
    title={InverseBench: Benchmarking Plug-and-Play Diffusion Models for Scientific Inverse Problems},
    author={Hongkai Zheng and Wenda Chu and Bingliang Zhang and Zihui Wu and Austin Wang and Berthy Feng and Caifeng Zou and Yu Sun and Nikola Borislavov Kovachki and Zachary E Ross and Katherine Bouman and Yisong Yue},
    booktitle={The Thirteenth International Conference on Learning Representations},
    year={2025},
    url={https://openreview.net/forum?id=U3PBITXNG6}
}

@misc{SBI,
    title={Simulation-{{Based Inference}}: {{A Practical Guide}}},
    author={Deistler, Michael and Boelts, Jan and Steinbach, Peter and Moss, Guy and Moreau, Thomas and Gloeckler, Manuel and Rodrigues, Pedro L. C. and Linhart, Julia and Lappalainen, Janne K. and Miller, Benjamin Kurt and Gon{\c c}alves, Pedro J. and Lueckmann, Jan-Matthis and Schr{\"o}der, Cornelius and Macke, Jakob H.},
    year = 2025,
    doi={10.48550/arXiv.2508.12939},
    archiveprefix={arXiv}
}

@article{
SBI-FR,
author = {Kyle Cranmer  and Johann Brehmer  and Gilles Louppe },
title = {The frontier of simulation-based inference},
journal = {Proceedings of the National Academy of Sciences},
volume = {117},
number = {48},
pages = {30055-30062},
year = {2020},
doi = {10.1073/pnas.1912789117},
URL = {https://www.pnas.org/doi/abs/10.1073/pnas.1912789117},
eprint = {https://www.pnas.org/doi/pdf/10.1073/pnas.1912789117}}

@article{DiffusionPrinciples,
    title={The principles of diffusion models},
    author={Lai, Chieh-Hsin and Song, Yang and Kim, Dongjun and Mitsufuji, Yuki and Ermon, Stefano},
    journal={arXiv preprint arXiv:2510.21890},
    year={2025}
}

@inproceedings{MIRA,
    title={{MIRA}: A Score for Conditional Distribution Accuracy and Model Comparison},
    author={Sammy Nasser Sharief and Justine Zeghal and Gabriel Missael Barco and Pablo Lemos and Yashar Hezaveh and Laurence Perreault-Levasseur},
    booktitle={Forty-third International Conference on Machine Learning},
    year={2026},
    url={https://openreview.net/forum?id=ra2t1V4nml}
}

@inproceedings{FlowMatching,
    title={Flow Matching for Generative Modeling},
    author={Yaron Lipman and Ricky T. Q. Chen and Heli Ben-Hamu and Maximilian Nickel and Matthew Le},
    booktitle={The Eleventh International Conference on Learning Representations },
    year={2023},
    url={https://openreview.net/forum?id=PqvMRDCJT9t}
}

@article{Tweedie,
    title={Functions of a statistical variate with given means, with special reference to Laplacian distributions},
    volume={43},
    DOI={10.1017/S0305004100023185},
    number={1},
    journal={Mathematical Proceedings of the Cambridge Philosophical Society},
    author={Tweedie, M. C. K.},
    year={1947},
    pages={41–49}
}

@inproceedings{DiamondMaps,
    title={Diamond Maps: Efficient Reward Alignment via Stochastic Flow Maps},
    author={Peter Holderrieth and Douglas Chen and Luca Eyring and Ishin Shah and Giri Anantharaman and Yutong He and Zeynep Akata and Tommi Jaakkola and Nicholas Matthew Boffi and Max Simchowitz},
    booktitle={Forty-third International Conference on Machine Learning},
    year={2026},
    url={https://openreview.net/forum?id=tAtpSwjsCB}
}

@misc{StrongStochasticFlowMaps,
    title={Strong Stochastic Flow Maps}, 
    author={Sam McCallum and Zander W. Blasingame and Timothy Herschell and Niklas Rindtorff and Alexander Tong and James Foster},
    year={2026},
    eprint={2606.01086},
    archivePrefix={arXiv},
    primaryClass={cs.LG},
    url={https://arxiv.org/abs/2606.01086}, 
}

@inproceedings{MMPS,
    title={Learning Diffusion Priors from Observations by Expectation Maximization},
    author={Fran{\c{c}}ois Rozet and G{\'e}r{\^o}me Andry and Francois Lanusse and Gilles Louppe},
    booktitle={The Thirty-eighth Annual Conference on Neural Information Processing Systems},
    year={2024},
    url={https://openreview.net/forum?id=7v88Fh6iSM}
}

@inproceedings{DPS,
    title={Diffusion Posterior Sampling for General Noisy Inverse Problems},
    author={Hyungjin Chung and Jeongsol Kim and Michael Thompson Mccann and Marc Louis Klasky and Jong Chul Ye},
    booktitle={The Eleventh International Conference on Learning Representations },
    year={2023},
    url={https://openreview.net/forum?id=OnD9zGAGT0k}
}

@misc{EnKG,
    title={Ensemble Kalman Diffusion Guidance: A Derivative-free Method for Inverse Problems},
    author={Hongkai Zheng and Wenda Chu and Austin Wang and Nikola Borislavov Kovachki and Ricardo Baptista and Yisong Yue},
    year={2025},
    url={https://openreview.net/forum?id=ykt6I21YQZ}
}

@inproceedings{TDS,
    title={Practical and Asymptotically Exact Conditional Sampling in Diffusion Models},
    author={Luhuan Wu and Brian L. Trippe and Christian A Naesseth and John Patrick Cunningham and David Blei},
    booktitle={Thirty-seventh Conference on Neural Information Processing Systems},
    year={2023},
    url={https://openreview.net/forum?id=eWKqr1zcRv}
}

@inproceedings{DAPS,
    title={Improving diffusion inverse problem solving with decoupled noise annealing},
    author={Zhang, Bingliang and Chu, Wenda and Berner, Julius and Meng, Chenlin and Anandkumar, Anima and Song, Yang},
    booktitle={Proceedings of the Computer Vision and Pattern Recognition Conference},
    pages={20895--20905},
    year={2025}
}

@inproceedings{PnP-DM,
    title={Principled Probabilistic Imaging using Diffusion Models as Plug-and-Play Priors},
    author={Zihui Wu and Yu Sun and Yifan Chen and Bingliang Zhang and Yisong Yue and Katherine Bouman},
    booktitle={The Thirty-eighth Annual Conference on Neural Information Processing Systems},
    year={2024},
    url={https://openreview.net/forum?id=Xq9HQf7VNV}
}

@inproceedings{MFM-GF,
    title={Meta Flow Maps enable scalable reward alignment},
    author={Peter Potaptchik and Adhi Saravanan and Abbas Mammadov and Alvaro Prat and Michael Samuel Albergo and Yee Whye Teh},
    booktitle={Forty-third International Conference on Machine Learning},
    year={2026},
    url={https://openreview.net/forum?id=K5gV8Yptne}
}

@article { SEnKF,
      author = "P. L. Houtekamer and Herschel L. Mitchell",
      title = "A Sequential Ensemble Kalman Filter for Atmospheric Data Assimilation",
      journal = "Monthly Weather Review",
      year = "2001",
      publisher = "American Meteorological Society",
      address = "Boston MA, USA",
      volume = "129",
      number = "1",
      doi = "10.1175/1520-0493(2001)129<0123:ASEKFF>2.0.CO;2",
      pages=      "123 - 137",
      url = "https://journals.ametsoc.org/view/journals/mwre/129/1/1520-0493_2001_129_0123_asekff_2.0.co_2.xml"
}

@article{IEnKS,
author = {Bocquet, M. and Sakov, P.},
title = {An iterative ensemble Kalman smoother},
journal = {Quarterly Journal of the Royal Meteorological Society},
volume = {140},
number = {682},
pages = {1521-1535},
doi = {https://doi.org/10.1002/qj.2236},
url = {https://rmets.onlinelibrary.wiley.com/doi/abs/10.1002/qj.2236},
eprint = {https://rmets.onlinelibrary.wiley.com/doi/pdf/10.1002/qj.2236},
year = {2014}
}

@article { MCF,
      author = "Jeffrey L. Anderson and Stephen L. Anderson",
      title = "A Monte Carlo Implementation of the Nonlinear Filtering Problem to Produce Ensemble Assimilations and Forecasts",
      journal = "Monthly Weather Review",
      year = "1999",
      publisher = "American Meteorological Society",
      address = "Boston MA, USA",
      volume = "127",
      number = "12",
      doi = "10.1175/1520-0493(1999)127<2741:AMCIOT>2.0.CO;2",
      pages=      "2741 - 2758",
      url = "https://journals.ametsoc.org/view/journals/mwre/127/12/1520-0493_1999_127_2741_amciot_2.0.co_2.xml"
}

@misc{StatBench,
      title={A Statistical Benchmark for Diffusion Posterior Sampling Algorithms}, 
      author={Martin Zach and Youssef Haouchat and Michael Unser},
      year={2025},
      eprint={2509.12821},
      archivePrefix={arXiv},
      primaryClass={eess.SP},
      url={https://arxiv.org/abs/2509.12821}, 
}

@misc{PostBench,
      title={PosteriorBench: From Point Estimates to Posterior Matching in Evaluating Generative Inverse Solvers}, 
      author={Jiachen Yao and Zi-Siang Hsu and Xi Deng and Aditi Gupta and Xin Ju and Sally M Benson and Gege Wen and Anima Anandkumar},
      year={2026},
      eprint={2609.20794},
      archivePrefix={arXiv},
      primaryClass={cs.LG},
      url={https://arxiv.org/abs/2609.20794}, 
}

@misc{BLADE,
      title={Blade: A Derivative-free Bayesian Inversion Method using Diffusion Priors}, 
      author={Hongkai Zheng and Austin Wang and Zihui Wu and Zhengyu Huang and Ricardo Baptista and Yisong Yue},
      year={2026},
      eprint={2510.10968},
      archivePrefix={arXiv},
      primaryClass={cs.LG},
      url={https://arxiv.org/abs/2510.10968}, 
}

@article{EKI,
   title={Ensemble Kalman methods for inverse problems},
   volume={29},
   ISSN={1361-6420},
   url={http://dx.doi.org/10.1088/0266-5611/29/4/045001},
   DOI={10.1088/0266-5611/29/4/045001},
   number={4},
   journal={Inverse Problems},
   publisher={IOP Publishing},
   author={Iglesias, Marco A and Law, Kody J H and Stuart, Andrew M},
   year={2013},
   month=Mar, pages={045001} }

@misc{TARP,
      title={Sampling-Based Accuracy Testing of Posterior Estimators for General Inference}, 
      author={Pablo Lemos and Adam Coogan and Yashar Hezaveh and Laurence Perreault-Levasseur},
      year={2023},
      eprint={2302.03026},
      archivePrefix={arXiv},
      primaryClass={stat.ML},
      url={https://arxiv.org/abs/2302.03026}, 
}

@misc{PPR,
      title={Predict-Project-Renoise: Sampling Diffusion Models under Hard Constraints}, 
      author={Omer Rochman-Sharabi and Gilles Louppe},
      year={2026},
      eprint={2601.21033},
      archivePrefix={arXiv},
      primaryClass={cs.LG},
      url={https://arxiv.org/abs/2601.21033}, 
}

@inproceedings{MAP_DPS,
    title={Rethinking Diffusion Posterior Sampling: From Conditional Score Estimator to Maximizing a Posterior},
    author={Tongda Xu and Xiyan Cai and Xinjie Zhang and Xingtong Ge and Dailan He and Ming Sun and Jingjing Liu and Ya-Qin Zhang and Jian Li and Yan Wang},
    booktitle={The Thirteenth International Conference on Learning Representations},
    year={2025},
    url={https://openreview.net/forum?id=GcvLoqOoXL}
}

@article{GMRES,
    address = {Philadelphia, PA, USA},
    author = {Saad, Youcef and Schultz, Martin H.},
    doi = {10.1137/0907058},
    issn = {0196-5204},
    journal = {SIAM Journal on Scientific and Statistical Computing},
    month = jul,
    number = 3,
    pages = {856--869},
    publisher = {Society for Industrial and Applied Mathematics},
    title = {{GMRES: A Generalized Minimal Residual Algorithm for Solving Nonsymmetric Linear Systems}},
    url = {http://dx.doi.org/10.1137/0907058},
    volume = 7,
    year = 1986
}

@inproceedings{DoucetSMC,
    title={A Tutorial on Particle Filtering and Smoothing: Fifteen years later},
    author={A. Doucet and A. M. Johansen},
    year={2008},
    url={https://api.semanticscholar.org/CorpusID:122725027}
}

@inproceedings{FPS,
    author={Dou, Zehao and Song, Yang},
    booktitle={International Conference on Learning Representations},
    editor={B. Kim and Y. Yue and S. Chaudhuri and K. Fragkiadaki and M. Khan and Y. Sun},
    pages={12069--12095},
    title={Diffusion Posterior Sampling for Linear Inverse Problem Solving: A Filtering Perspective},
    url={https://proceedings.iclr.cc/paper_files/paper/2024/file/333bbde5ed6397cd9bc5bac552b3b7a6-Paper-Conference.pdf},
    volume={2024},
    year={2024}
}

@article{3DVar,
    author={Lorenc, A. C. and Ballard, S. P. and Bell, R. S. and Ingleby, N. B. and Andrews, P. L. F. and Barker, D. M. and Bray, J. R. and Clayton, A. M. and Dalby, T. and Li, D. and Payne, T. J. and Saunders, F. W.},
    title={The Met. Office global three-dimensional variational data assimilation scheme},
    journal={Quarterly Journal of the Royal Meteorological Society},
    volume={126},
    number={570},
    pages={2991-3012},
    doi={https://doi.org/10.1002/qj.49712657002},
    url={https://rmets.onlinelibrary.wiley.com/doi/abs/10.1002/qj.49712657002},
    eprint={https://rmets.onlinelibrary.wiley.com/doi/pdf/10.1002/qj.49712657002},
    year={2000}
}

@inproceedings{ProbabilisticForecastingSI,
    title={Probabilistic Forecasting with Stochastic Interpolants and F\"ollmer Processes},
    author={Yifan Chen and Mark Goldstein and Mengjian Hua and Michael Samuel Albergo and Nicholas Matthew Boffi and Eric Vanden-Eijnden},
    booktitle={Forty-first International Conference on Machine Learning},
    year={2024},
    url={https://openreview.net/forum?id=UQYXZdca92}
}

@inproceedings{LOLA,
    title={Lost in Latent Space: An Empirical Study of Latent Diffusion Models for Physics Emulation},
    author={Fran{\c{c}}ois Rozet and Ruben Ohana and Michael McCabe and Gilles Louppe and Francois Lanusse and Shirley Ho},
    booktitle={The Thirty-ninth Annual Conference on Neural Information Processing Systems},
    year={2025},
    url={https://openreview.net/forum?id=xoNrbfbekM}
}

@inproceedings{DDPM,
    author={Ho, Jonathan and Jain, Ajay and Abbeel, Pieter},
    title={Denoising diffusion probabilistic models},
    year={2020},
    isbn={9781713829546},
    publisher={Curran Associates Inc.},
    address={Red Hook, NY, USA},
    booktitle={Proceedings of the 34th International Conference on Neural Information Processing Systems},
    articleno={574},
    numpages={12},
    location={Vancouver, BC, Canada},
    series={NIPS '20}
}

@article{SDE,
    title = {Reverse-time diffusion equation models},
    journal = {Stochastic Processes and their Applications},
    volume = {12},
    number = {3},
    pages = {313-326},
    year = {1982},
    issn = {0304-4149},
    doi = {https://doi.org/10.1016/0304-4149(82)90051-5},
    url = {https://www.sciencedirect.com/science/article/pii/0304414982900515},
    author = {Brian D.O. Anderson}
}

@inproceedings{Exponential_solver,
    title={{F}ast {S}ampling of {D}iffusion {M}odels with {E}xponential {I}ntegrator},
    author={Qinsheng Zhang and Yongxin Chen},
    booktitle={The Eleventh International Conference on Learning Representations },
    year={2023},
    url={https://openreview.net/forum?id=Loek7hfb46P}
}

@Article{CRPS,
    journal={Journal of the American Statistical Association},
    author={Gneiting, Tilmann and Raftery, Adrian E.},
    title={Strictly Proper Scoring Rules, Prediction, and Estimation},
    year={2007},
    month={March},
    pages={359-378},
    volume={102},
    number={None},
    doi={None},
    url={https://ideas.repec.org/a/bes/jnlasa/v102y2007p359-378.html},
}
\bibliographystyle{iclr2027_conference}

\newpage
\appendix

\section{The KPS update in detail} \label{appendice:method}

\subsection{Annealed conditional chain} \label{appendice:annealed}

Restricted to the schedule $0 = t_0 < \dots < t_T = 1$, the forward process of \Eqref{eq:forward_diffusion_process} is a Markov chain $x_0 \to x_1 \to \dots \to x_T$ with $x_0 = x$. Its reversal is Markov as well,
\begin{equation} \label{eq:path}
    p(x_{0:T}) = p(x_T) \prod_{k=1}^{T} p(x_{k-1} \mid x_k).
\end{equation}
The observation depends on the path only through $x_0$, so conditioning on $y$ multiplies \Eqref{eq:path} by the single ratio $p(y \mid x_0)/p(y)$, which telescopes along the chain,
\begin{equation} \label{eq:telescope}
    \frac{p(y \mid x_0)}{p(y)} = \frac{p(y \mid x_T)}{p(y)} \prod_{k=1}^{T} \frac{p(y \mid x_{k-1})}{p(y \mid x_k)}.
\end{equation}
Pairing each factor of \Eqref{eq:telescope} with the corresponding factor of \Eqref{eq:path},
\begin{equation} \label{eq:path_posterior}
    p(x_{0:T} \mid y)
    = \underbrace{p(x_T)\, \frac{p(y \mid x_T)}{p(y)}}_{=\, p(x_T \mid y)}
    \; \prod_{k=1}^{T} \underbrace{p(x_{k-1} \mid x_k)\, \frac{p(y \mid x_{k-1})}{p(y \mid x_k)}}_{=\, p(x_{k-1} \mid x_k,\, y)} .
\end{equation}
The first identification is Bayes' rule. The second is Bayes' rule at fixed $x_k$, using $p(y \mid x_{k-1}, x_k) = p(y \mid x_{k-1})$ as $x_k$ is independent of $x_0$, hence of $y$, given $x_{k-1}$. Integrating out $x_{1:T}$ gives the exact identity
\begin{equation}
    p(x \mid y) = \int p(x_T \mid y) \prod_{k=1}^{T} p(x_{k-1} \mid x_k, y) \, \mathrm{d}x_{1:T}.
\end{equation}
\Eqref{eq:annealed_chain} replaces $p(x_T \mid y)$ by $p(x_T) \approx \mathcal{N}(0, \Sigma_1)$. This is its only approximation, and it is mild, since $p(x_T \mid y)/p(x_T) = p(y \mid x_T)/p(y) \to 1$ as the noise at $t_T = 1$ erases what $x_T$ carries about $x$.

\paragraph{Bridge.} Marginalizing each transition over the clean variable,
\begin{equation}
    p(x_{k-1} \mid x_k, y) = \int p(x \mid x_k, y)\, p(x_{k-1} \mid x_k, x, y) \, \mathrm{d}x,
\end{equation}
where $p(x_{k-1} \mid x_k, x, y) = p(x_{k-1} \mid x_k, x)$ since the noisy variables are independent of $y$ given $x$, which gives \Eqref{eq:transition_decomposition}. For $s < t$, the forward transition is $p(x_t \mid x_s) = \mathcal{N}(\alpha_{t|s} x_s, \sigma_{t|s}^2 I)$ with $\alpha_{t|s} = \alpha_t / \alpha_s$ and $\sigma_{t|s}^2 = \sigma_t^2 - \alpha_{t|s}^2 \sigma_s^2$. Bayes' rule on this kernel and on $p(x_s \mid x)$ of \Eqref{eq:transition_kernel_diffusion} gives a valid bridge in closed form (as developed in \cite{DiffusionPrinciples}),
\begin{equation} \label{eq:bridge}
    p(x_s \mid x_t, x) = \mathcal{N}\!\left( \frac{\alpha_{t|s}\sigma_s^{2}}{\sigma_t^{2}}\, x_t + \frac{\alpha_s \sigma_{t|s}^{2}}{\sigma_t^{2}}\, x ,\; \frac{\sigma_s^{2}\sigma_{t|s}^{2}}{\sigma_t^{2}}\, I \right),
\end{equation}
used with $s = t_{k-1}$ and $t = t_k$ in line 8 of Algorithm~\ref{alg:KPS}.

\subsection{Prior-factor moments} \label{appendice:prior_moments}

The mean and covariance of \Eqref{eq:surrogate_prior} both come from the denoiser. Rearranging
\Eqref{eq:first_order_Tweedie} gives
$\mathbb{E}[x \mid x_t] = \alpha_t^{-1}\bigl(x_t + \sigma_t^2 \nabla_{\!x_t}\log p(x_t)\bigr)$,
and differentiating it with respect to $x_t$,
\begin{equation} \label{eq:vt_derivation}
    \nabla_{\!x_t}^{\top}\mathbb{E}[x \mid x_t]
    = \alpha_t^{-1}\bigl(I + \sigma_t^{2}\nabla^{2}_{\!x_t}\log p(x_t)\bigr) .
\end{equation}
The second-order Tweedie identity for the kernel of \Eqref{eq:transition_kernel_diffusion} is
$\mathbb{V}[x \mid x_t] = \alpha_t^{-2}\sigma_t^{2}\bigl(I + \sigma_t^{2}\nabla^{2}_{\!x_t}\log p(x_t)\bigr)$,
so combining the two eliminates the Hessian and leaves
\begin{equation} \label{eq:vt}
    V_t \;\triangleq\; \mathbb{V}[x \mid x_t] \;=\; \alpha_t^{-1}\sigma_t^{2}\,
    \nabla_{\!x_t}^{\top}\mathbb{E}[x \mid x_t] ,
\end{equation}
which is the expression used in Section~\ref{section: correction}. Only a
vector--Jacobian product through the denoiser is ever needed, never the matrix itself. Note that $V_t$ is the covariance of $p(x \mid x_t)$, not of the cloud. The cloud covariance $C_{xx}$ enters only the fit of the slope (Appendix~\ref{appendice:surrogate}). Substituting it for $V_t$ in the gain would use the wrong prior factor in \Eqref{eq:inner_target}.

\subsection{Gaussian surrogate} \label{appendice:surrogate}

Two Gaussians enter the update, with different roles. The likelihood surrogate is fitted once over the whole cloud, whose particles are denoised from different anchors, so that its law at level $t$ is
\begin{equation} \label{eq:cloud_law}
    \pi_t(x) = \int p(x \mid x_t)\, p(x_t \mid y)\, \mathrm{d}x_t .
\end{equation}
It is then combined, particle by particle, with the local prior $\mathcal{N}(\mu_t^{(i)}, V_t^{(i)})$ of \Eqref{eq:surrogate_prior}. At high noise, $\pi_t \approx p(x)$; as the anchors carry $y$, it approaches $p(x \mid y)$, so the linearization is taken where the posterior has mass (Section~\ref{section: gibbs}).

\paragraph{Fitting over the cloud.} Let $x \sim \pi_t$ and $y \sim p(y \mid x)$, and approximate their joint by the Gaussian with the same first two moments,
\begin{equation} \label{eq:joint_moments}
    p(x, y) \approx \mathcal{N}\!\left(
    \begin{bmatrix} \mu_x \\ \mu_y \end{bmatrix},
    \begin{bmatrix} C_{xx} & C_{xy} \\ C_{yx} & C_{yy} \end{bmatrix} \right),
    \qquad C_{xy} = C_{yx}^{\top}.
\end{equation}
If $x \sim \mathcal{N}(\mu_x, C_{xx})$ and $y = Ax + b + \varepsilon$ with $\varepsilon \sim \mathcal{N}(0, \Sigma_y)$ independent of $x$, the joint must take the form
\begin{equation} \label{eq:joint_surrogate}
    \mathcal{N}\!\left(
    \begin{bmatrix} \mu_x \\ A\mu_x + b \end{bmatrix},
    \begin{bmatrix} C_{xx} & C_{xx} A^{\top} \\ A C_{xx} & A C_{xx} A^{\top} + \Sigma_y \end{bmatrix} \right),
\end{equation}
where $\mathrm{Cov}(y, x) = \mathbb{E}\big[(A(x - \mu_x) + \varepsilon)(x - \mu_x)^{\top}\big] = A C_{xx}$, and the lower block follows from the independence of $\varepsilon$ and $x$. Equating \Eqref{eq:joint_surrogate} and \Eqref{eq:joint_moments} block by block,
\begin{equation}
    C_{yx} = A C_{xx}, \qquad \mu_y = A\mu_x + b, \qquad C_{yy} = A C_{xx} A^{\top} + \Sigma_y ,
\end{equation}
and solving in order gives \Eqref{eq:slr},
\begin{equation}
    A = C_{yx} C_{xx}^{-1}, \qquad
    b = \mu_y - A\mu_x, \qquad
    \Sigma_y = C_{yy} - A C_{xx} A^{\top} = C_{yy} - C_{yx} C_{xx}^{-1} C_{xy}.
\end{equation}
KPS-Hybrid uses the empirical moments of the pairs $\{x^{(i)}, y^{(i)}\}$. Nothing requires $\eta$ to be additive or Gaussian: only the moments of $(x, y)$ enter, and $\Sigma_y$ absorbs both the stochasticity of $\mathcal{A}$ and the misfit of the affine model.

\paragraph{Updating each particle.} The fitted likelihood is shared across particles but the prior is not. For each particle, dropping the index $i$, the local prior $\mathcal{N}(\mu_t, V_t)$ and the fitted likelihood give the joint
\begin{equation} \label{eq:joint_local}
    p(x, y \mid x_t) \approx \mathcal{N}\!\left(
    \begin{bmatrix} \mu_t \\ A\mu_t + b \end{bmatrix},
    \begin{bmatrix} V_t & V_t A^{\top} \\ A V_t & A V_t A^{\top} + \Sigma_y \end{bmatrix} \right),
\end{equation}
whose conditional on $y$ is \Eqref{eq:kalman}, with $K = V_t A^{\top}(A V_t A^{\top} + \Sigma_y)^{-1}$. The cloud covariance $C_{xx}$ enters only the fit of $A$.

\paragraph{Least-squares view.} As explained in \cite{EnKG}, the same $(A, b)$ minimize $\mathbb{E}_{\pi_t}\lVert y - Ax - b \rVert^2$, whose stationarity conditions are $b = \mu_y - A\mu_x$ and $A C_{xx} = C_{yx}$. For an arbitrary slope, the residual covariance is
\begin{equation} \label{eq:residual_cov}
    \mathrm{Cov}(y - Ax) = C_{yy} - A C_{xy} - C_{yx} A^{\top} + A C_{xx} A^{\top},
\end{equation}
which reduces to $C_{yy} - A C_{xx} A^{\top}$ only when $A C_{xx} = C_{yx}$. Neither variant uses that slope, since KPS-Hybrid truncates its rank and KPS-Gradient uses Jacobians, so $\Sigma_y$ is estimated as a residual covariance directly (Appendix~\ref{appendice:sigma_estimation}).

\paragraph{Rank.} Estimated from $N$ pairs, $C_{xx}$ has rank at most $N - 1 \ll n$, hence the pseudo-inverse $A = C_{yx} C_{xx}^{\dagger}$: the minimum-norm least-squares slope, which predicts $y$ along the directions spanned by the centred cloud and is zero on their complement.

\subsection{Ensemble realization} \label{appendice:ensemble}

\paragraph{Drawing the ensemble.} \label{appendice:draw}
Each particle is denoised from its own anchor by integrating \Eqref{eq:generative_SDE} from $t$ down to $0$, costing a few denoiser evaluations and no simulator calls.
The draw must be a \emph{sample} of $p(x \mid x_t)$ rather than the Tweedie mean as the surrogate
of \Eqref{eq:slr} is estimated from the scatter of the pairs $\{x^{(i)}, y^{(i)}\}$, and a cloud
collapsed onto the conditional mean carries no scatter to fit. In practice, we use a deterministic
probability-flow as inner sampler rather than a stochastic reversal.

\paragraph{Moment matching.} \Eqref{eq:ensemble_update} reproduces the moments of \Eqref{eq:kalman} particle by particle, conditionally on the anchor. Given $x_t^{(i)}$, $x^{(i)}$ has mean $\mu_t^{(i)}$ and covariance $V_t^{(i)}$, and the fitted surrogate $y^{(i)} = A x^{(i)} + b + \varepsilon^{(i)}$ with $\varepsilon^{(i)} \sim \mathcal{N}(0, \Sigma_y)$ independent of $x^{(i)}$. Dropping the index,
\begin{align}
    \mathbb{E}\big[x^{+} \mid x_t\big] &= \mu_t + K(y - A\mu_t - b), \\
    \mathrm{Cov}\big[x^{+} \mid x_t\big] &= (I - KA)V_t(I - KA)^{\top} + K\Sigma_y K^{\top} = (I - KA)V_t ,
\end{align}
the last equality holding for the gain of \Eqref{eq:kalman}. These moments are over the draw of the particle and of the simulator noise, not over the ensemble, which enters only through $(A, b, \Sigma_y)$. Each updated particle is thus one draw from its own local posterior, the first block of \Eqref{eq:gibbs_sweep}, and the updated cloud is a mixture of such draws over anchors rather than an ensemble approximating a single Gaussian. The cross term vanishes because $\varepsilon^{(i)}$ is independent of $x^{(i)}$: querying the simulator with its noise makes the innovation $y - y^{(i)}$ carry a draw of $\mathcal{N}(0, \Sigma_y)$, which removes the perturbed observations a stochastic ensemble Kalman filter would need.

\paragraph{Incremental versus anchored updates.} \label{appendice:anchoring}
Each particle moves from its own position. The anchored alternative
$x^{(i)+} = \mu_t + K(y - y^{(i)})$ places every particle at a common point plus a
residual-driven offset, so its analysis covariance is $K\Sigma_yK^{\top}$ alone: the prior
spread $V_t$ is discarded rather than contracted, and the ensemble collapses. The distinction is
a property of the update \emph{form}, not of the quality of its ingredients. The anchored form
collapses even with an exact $A$ and an exact $\Sigma_y$, whereas \Eqref{eq:ensemble_update}
retains $(I - KA)V_t$, the posterior covariance of the surrogate.

\subsection{Low-rank estimation and linear solves} \label{appendice:lowrank}

\paragraph{KPS-Hybrid.} The fitted slope is kept factored, $A = W V_h^{\top}$ with $r$ columns,
never as a $d \times n$ matrix. With $M = V_h^{\top} V_t V_h$, $G = W^{\top}W$ and
$\Sigma_y = \sigma_y^{2}I$, the push-through identity
\begin{equation} \label{eq:pushthrough}
    W^{\top}\bigl(W M W^{\top} + \sigma_y^{2} I\bigr)^{-1}
    = \bigl(\sigma_y^{2} I_r + G M\bigr)^{-1} W^{\top}
\end{equation}
reduces the whole step to one $r \times r$ solve. The equivalent Woodbury form is algebraically
identical but numerically fragile here: it recovers the step as a difference divided by
$\sigma_y^{2}$, and since $AV_tA^{\top}$ has rank $r$ while $d$ is in the thousands,
$\sigma_y^{2}I$ is the only term making the system invertible and that difference is a near-exact
cancellation over the remaining $d - r$ directions, so dividing it by a small $\sigma_y^{2}$
amplifies the rounding error by $1/\sigma_y^{2}$. \Eqref{eq:pushthrough} never divides by
$\sigma_y^{2}$. We additionally project $M$ onto the positive semi-definite cone, which is
required rather than cosmetic. $V_t$ of \Eqref{eq:vt} is the Jacobian of a learned network and is
not symmetric, so $M$ can be indefinite, and an exact solve of an indefinite system returns an
amplifying step rather than a gain.

\paragraph{KPS-Gradient.} Here $A$ is implicit and admits no low-rank factorization, so the
inverse is applied by GMRES \citep{GMRES} on $u \mapsto A V_t A^{\top} u + \sigma_y^{2} u$, each
iteration costing one Jacobian-vector and one vector-Jacobian product through the simulator and
one through the denoiser, following the same idea as \cite{MMPS}. GMRES rather than conjugate gradients because the operator is not guaranteed symmetric nor positive definite. For an exact denoiser $V_t$ would be proportional to a Hessian by \Eqref{eq:vt}, but a
learned network's Jacobian is the Hessian of nothing. CG assumes symmetry to keep its search
directions conjugate and is unstable here, whereas GMRES assumes neither symmetry nor
definiteness.

\subsection{Estimating \texorpdfstring{$\Sigma_y$}{Sigma y} out of sample} \label{appendice:sigma_estimation}

For a given slope, the covariance the surrogate needs is that of the residual, \Eqref{eq:residual_cov}. Its in-sample estimate is biased low since a regression on $N$ pairs has up to $N - 1$ free directions. At full rank it interpolates its own pairs and returns a zero residual however poor the linearization is. We therefore use two-fold cross-validation. Split the particles into halves $\mathcal{I}_1, \mathcal{I}_2$, fit $(A_f, b_f)$ on $\mathcal{I}_f$ with the regression of Appendix~\ref{appendice:lowrank}, and score each fit on the other half,
\begin{equation} \label{eq:sigma_cv}
    \sigma_y^{2} = \frac{1}{N d} \sum_{f=1}^{2} \; \sum_{i \in \mathcal{I}_{3-f}} \big\lVert y^{(i)} - A_f x^{(i)} - b_f \big\rVert_2^{2},
    \qquad \Sigma_y = \sigma_y^{2} I .
\end{equation}
Both folds reuse the simulated pairs, so the estimate costs no simulator call. A full $d \times d$ covariance cannot be estimated from $N \ll d$ pairs. An isotropic one can, and it keeps the solve of Appendix~\ref{appendice:lowrank} at size $r \times r$. Because $\sigma_y^2$ contains both the simulator noise and the misfit of the affine model, it shrinks the gain $K = V_t A^{\top}(A V_t A^{\top} + \sigma_y^2 I)^{-1}$ exactly where the linearization is poor, which prevents over-stepping at low noise levels, where the misfit is large relative to $V_t$.

\subsection{Gibbs loop at fixed noise level} \label{appendice:gibbs}

At fixed $t$, one sweep of \Eqref{eq:gibbs_sweep} draws the clean variable and re-noises it through the forward kernel, which defines the Markov kernel
\begin{equation} \label{eq:corrector}
    K_t(x_t' \mid x_t) = \int p(x_t' \mid x)\, p(x \mid x_t, y)\, \mathrm{d}x ,
    \qquad p(x \mid x_t, y) \propto p(x \mid x_t)\, p(y \mid x).
\end{equation}
This is the corrector of \citet{PPR}, introduced to sample under a hard constraint $x \in \mathcal{C}$, with the likelihood $p(y \mid x)$ in place of the indicator $\mathbf{1}_{\mathcal{C}}(x)$ in the inner conditional.

\paragraph{Invariance and convergence.} If $x_t \sim p(x_t \mid y)$,
\begin{align}
    \int p(x' \mid x_t, y)\, p(x_t \mid y)\, \mathrm{d}x_t &= p(x' \mid y), \\
    \int p(x_t' \mid x')\, p(x' \mid y)\, \mathrm{d}x' = \int p(x_t' \mid x', y)\, p(x' \mid y)\, \mathrm{d}x' &= p(x_t' \mid y),
\end{align}
using $p(x_t \mid x, y) = p(x_t \mid x)$, so $p(x_t \mid y)$, the marginal \Eqref{eq:annealed_chain} assumes at every level, is stationary for $K_t$. Since $p(x_t' \mid x)$ is Gaussian with full support, $K_t$ has a density that is positive everywhere, which makes this stationary distribution unique and gives $K_t^M q \to p(x_t \mid y)$ as $M \to \infty$ for any initial law $q$, the likelihood analogue of \citet[Proposition~3.1]{PPR}.

\paragraph{Approximate corrector.} KPS replaces $p(x \mid x_t, y)$ by the surrogate $q(x \mid x_t, y)$ of \Eqref{eq:kalman}, giving $\hat{K}_t(x_t' \mid x_t) = \int p(x_t' \mid x)\, q(x \mid x_t, y)\, \mathrm{d}x$, whose stationary distribution is no longer $p(x_t \mid y)$. \citet[Appendix~C]{PPR} decompose the error of such an approximate corrector, with a point estimate as inner approximation, into a mixing term that decays exponentially with $M$ and an irreducible bias of the inner approximation. In KPS the second term is the bias of the Gaussian surrogate. The sweeps forget the initialization of the level, not the bias of $q$.

\paragraph{Consistency and contraction.} Let $r$ be the law of the cloud after an update, and $(rP_t)(x_t) = \int r(x)\, p(x_t \mid x)\, \mathrm{d}x$ its push-forward through \Eqref{eq:transition_kernel_diffusion}. After the re-noise, the pair has law $r(x)\, p(x_t \mid x)$, whose conditional is the forward kernel exactly, whatever the error in $r$. As $p(x_t \mid y) = \big(p(\cdot \mid y)P_t\big)(x_t)$, both laws go through the same kernel, and the data-processing inequality gives, for any $f$-divergence $D$,
\begin{equation}
    D\big(rP_t \,\|\, p(x_t \mid y)\big) \le D\big(r \,\|\, p(x \mid y)\big).
\end{equation}
The re-noise therefore never amplifies the error it receives and, since $P_t$ adds noise, typically contracts it. This is a single-step statement, not a bound on the whole chain. Without it, the uncorrected $x_k$ would enter $x_{k-1}$ directly through the bridge of \Eqref{eq:bridge}. As noted by \citet{PPR}, re-noising also restores the noise level and injects the stochasticity the corrector needs to mix. Here it lets the next update, refitted around particles that already carry $y$, reach modes that the unimodal \Eqref{eq:kalman} cannot.

\paragraph{Advancing the chain.} As in the predictor-corrector structure of \citet{PPR}, each level is left by a predictor step: the last sweep replaces the re-noise by the bridge $x_{k-1} \sim p(x_{k-1} \mid x_k, x)$ (Algorithm~\ref{alg:KPS}, line 8). Composed with the update, this is \Eqref{eq:transition_decomposition}, so the correction of level $k$ is carried to level $k-1$.

\subsection{Variants and cost} \label{appendice:variants}

The variants differ only in the slope $A$ and share the prior draw, $V_t$, held-out $\Sigma_y$, incremental update and Gibbs loop.

\begin{table}[H]
\centering
\caption{Per-particle cost of one call to \textsc{Update}. $n_{\mathrm{ODE}}$ is the number of ODE steps of the prior draw, $n_{\mathrm{K}}$ the Krylov dimension corresponding to solver steps, and $r$ the regression rank.}
\label{tab:variants}
\begin{tabular}{lcc}
\toprule
 & KPS-Hybrid & KPS-Gradient \\
\midrule
Slope $A$ & regression on $\{x^{(i)}, y^{(i)}\}$ & $\nabla_x \mathcal{A}(x^{(i)}, \eta^{(i)})$ \\
Rank of $A$ & $\min(r, N - 1)$ & full \\
Simulator & black box & differentiable \\
Linear solve & $r \times r$, \Eqref{eq:pushthrough} & GMRES, matrix-free \\
\midrule
Simulator calls & $1$ & $1$ \\
Simulator JVPs / VJPs & -- & $n_{\mathrm{K}}$ / $n_{\mathrm{K}} + 1$ \\
Denoiser evaluations (prior draw) & $n_{\mathrm{ODE}}$ & $n_{\mathrm{ODE}}$ \\
Denoiser VJPs (applying $V_t$) & $r$ & $n_{\mathrm{K}} + 1$ \\
\bottomrule
\end{tabular}
\end{table}

The simulator budget is $MTN$ calls for both variants. Neither variant is free of differentiation. KPS-Hybrid needs no simulator derivative, but applies $V_t$ of \Eqref{eq:vt} to the $r$ columns of $V_h$ through $r$ vector-Jacobian products with the denoiser, after which the gain requires no further product (Appendix~\ref{appendice:lowrank}). KPS-Gradient needs, per Krylov iteration, one simulator JVP, one simulator VJP and one denoiser VJP, plus one of each VJP to apply the final gain. These derivatives do not count against the simulator budget but dominate wall time, and $n_{\mathrm{K}}$ is the setting that most affects the accuracy of KPS-Gradient. Using the per-particle $A^{(i)}$ rather than the ensemble average of \Eqref{eq:stein} divides the simulator JVPs by $N$, and all products are batched over the cloud. With $A^{(i)}$, the particles of KPS-Gradient couple only through $\sigma_y^2$.

\subsection{Cost comparison with baselines}
\label{app:cost}
\begin{table}[h]
\centering
\caption{Forward-model calls per sampling run, with $K$ particles, $T$ noise levels or outer iterations, $N$ inner Langevin steps and $M$ Gibbs sweeps. Baselines are described in Appendix~\ref{appendice:baselines}.}
\label{tab:cost}
\begin{tabular}{lcc}
\toprule
Method & Forward-model calls & Gradient-free \\
\midrule
DPS, MMPS, TDS & $O(KT)$ & $\times$ \\
EnKG & $O(KT)$ & \checkmark \\
DAPS, PnP-DM & $O(KTN)$ & $\times$ \\
BLADE & $O(KTN)$ & \checkmark \\
KPS-Hybrid & $O(KTM)$ & \checkmark \\
KPS-Gradient & $O(KTM)$ & $\times$ \\
\bottomrule
\end{tabular}
\end{table}
For instance, BLADE runs 25 split Gibbs iterations of 50 Langevin steps on Navier--Stokes which is 1{,}250 simulator calls per particle, against 64 for KPS ($T = 32$, $M = 2$).

\section{Metrics} \label{appendice:metrics}
In our experiments (Section \ref{section: experiments}), we compare KPS against baseline methods in terms of accuracy and calibration. We describe the main metrics below and refer interested readers to InverseBench \citep{InverseBench} for further details on the other metrics used in our evaluation.

\subsection{Skill}
The skill of an ensemble of $N$ particles $\left \{ x_{i} \right \}_{1 \leq i \leq N}$ is defined as the RMSE of the ensemble mean
\begin{equation} \label{eq:skill}
    \mathrm{Skill} = \sqrt{\left \langle \left(x^{*} - \frac{1}{N} \sum_{i=1}^{N} x_{i} \right)^{2} \right \rangle }
\end{equation}
where $\langle \cdot \rangle$ denotes the spatial mean operator and $x^{*}$ the ground truth. The average skill reported in Section \ref{section: latent diffusion} is computed over 50 reference pairs $(x^{*}, y^{*})$ using $N=64$ samples per method for each pair.

\subsection{Spread-to-skill ratio (SSR)}
The spread of an ensemble of $N$ particles $\left \{ x_{i} \right \}_{1 \leq i \leq N}$ is defined as the ensemble standard deviation
\begin{equation} \label{eq:spread}
    \mathrm{Spread} = \sqrt{\left \langle \frac{1}{N-1} \sum_{i=1}^{N} \left(x_{i} - \frac{1}{N} \sum_{j=1}^{N} x_{j} \right)^{2} \right \rangle}.
\end{equation}
A well-calibrated posterior sampling algorithm should have a spread-to-skill ratio of 1, which is a necessary but not sufficient condition. Ratios below one indicate overconfident estimates, whereas ratios above one indicate underconfident estimates. We report the SSR in Sections \ref{section: latent diffusion} and \ref{section: inverse bench} as a simple measure of calibration directly derived from the skill (which measures accuracy).

\subsection{Continuous ranked probability score}
The CRPS score \citep{CRPS} of a posterior sampling experiment is defined as
\begin{equation} \label{eq:CRPS}
    \mathrm{CRPS} = \frac{1}{N} \sum_{i=1}^{N} \lVert x^{*} - x_{i} \rVert_{L_1} - \frac{1}{2N(N-1)} \sum_{i,j} \lVert x_{i} - x_{j} \rVert_{L_1}   
\end{equation}
where $N$ corresponds to the number of particles $\left \{ x_{i} \right \}_{1 \leq i \leq N}$ and $x^{*}$ to the ground truth. The first term penalizes the average divergence from the ground truth while the second term encourages spread. Therefore, the CRPS is lowest when the distribution of the ensemble matches the ground-truth posterior distribution.

\subsection{TARP: Tests of Accuracy with Random Points \citep{TARP}}
TARP assesses posterior calibration through a sample-based coverage test. For each reference pair $(x^{*}, y^{*})$, it draws a random reference point and measures the fraction of posterior samples that are closer to this point than the ground truth. Repeating this procedure over a range of nominal credibility levels yields an expected coverage curve. A well-calibrated posterior sampling algorithm produces a curve that closely follows the diagonal, as illustrated by KPS-G on the black-hole imaging problem (leftmost panel of Figure \ref{fig:ibench-calibration}).  In contrast, an overconfident algorithm tends to produce a curve that first lies above and then below the diagonal, as observed for KPS-H on the same problem. Conversely, an underconfident algorithm tends to produce a curve that first lies below and then above the diagonal.

\subsection{MIRA \citep{MIRA}}
MIRA provides a scalar measure of posterior calibration specifically designed to facilitate model comparison. It constructs regions around randomly sampled centers and compares the number of posterior samples falling within each region with whether the ground truth lies within it. A well-calibrated posterior sampling algorithm achieves an expected score of $2/3$ in the large-sample limit, as observed for KPS-H on the latent diffusion problem (right panel of Figure \ref{fig:latent_metrics}, where the shaded gray band represents the uncertainty due to the finite number of experiments used to compute the score). Overconfident algorithms tend to achieve scores below $2/3$, whereas underconfident algorithms tend to achieve scores above $2/3$. MIRA complements TARP by providing a scalar measure that allows methods to be ranked easily, addressing the difficulty of quantifying and comparing deviations from the diagonal in TARP plots.

\section{InverseBench experiments} \label{appendice:ibench}

\subsection{Setup} \label{appendice:ibench-setup}

\begin{table}[H]
  \centering
  \label{tab:ibench-config}
  \caption{InverseBench problems, with forward models and priors from \citet{InverseBench}. $\sigma_{\mathrm{noise}}$ is the additive observation noise at evaluation (black-hole imaging uses the thermal noise of the visibilities instead); the last column gives the test instances.}
    \small
\setlength{\tabcolsep}{4pt}
\sloppy
\begin{tabular}{@{}p{0.17\linewidth}p{0.28\linewidth}p{0.06\linewidth}p{0.22\linewidth}p{0.11\linewidth}@{}}
\toprule
Problem & Forward model & $\sigma_{\text{noise}}$ & Prior & Instances \\
\midrule
\raggedright\sloppy Black-hole imaging & \raggedright\sloppy EHT visibilities, 64$\times$64 image, \texttt{vis\_thermal} noise, \texttt{direct} transform & 0 & \raggedright\sloppy \texttt{\scriptsize blackhole-50k} & 100 (0--99) \\
\raggedright\sloppy Inverse scattering & \raggedright\sloppy 128$\times$128 permittivity, 20 transmitters $\times$ 360 receivers, wavenumber 6 & 0.0001 & \raggedright\sloppy \texttt{\scriptsize inv-scatter-5m} & 100 (0--99) \\
\raggedright\sloppy Navier--Stokes & \raggedright\sloppy vorticity at $t=1.0$, Re${}=200.0$, 128$^2$ downsampled $\times$2 & 0.0001 & \raggedright\sloppy \texttt{\scriptsize ns-5m} & 10 (0--9) \\
\bottomrule
\end{tabular}

\end{table}

\begin{table}[h!]
  \centering
  \caption{KPS settings on InverseBench: ensemble size $N$, noise levels $T$, Gibbs sweeps per level $M$, regression rank $r$ (Hybrid), GMRES Krylov dimension (Gradient) corresponding to number of solver steps, ODE steps to draw each particle from $p(x \mid x_t)$, and noise range $[\sigma_{\min}, \sigma_{\max}]$ of the schedule.}
    \begin{tabular}{llrrrrrrrr}
\toprule
Variant & Slope & $N$ & $T$ & $M$ & $r$ & Krylov & ODE & $\sigma_{\max}$ & $\sigma_{\min}$ \\
\midrule
KPS-G & averaged Jacobian & 16 & 32 & 2 & -- & 8 & 4 & 80 & 0.05 \\
KPS-H & ensemble regression & 64 & 32 & 2 & 32 & -- & 4 & 80 & 0.05 \\
KPS-H & ensemble regression & 128 & 32 & 2 & 32 & -- & 4 & 80 & 0.05 \\
KPS-H & ensemble regression & 256 & 32 & 2 & 32 & -- & 4 & 80 & 0.05 \\
KPS-H & ensemble regression & 512 & 32 & 2 & 32 & -- & 4 & 80 & 0.05 \\
\bottomrule
\end{tabular}

  \label{tab:ibench-sampler}
    
\end{table}

\subsection{Point-wise accuracy} \label{appendice:ibench-bench}

Baseline numbers are reproduced from \citet{InverseBench} and were obtained with an explicit likelihood. KPS uses only simulator queries, so the comparison is indicative rather than controlled.

\begin{table}[h]
  \centering
  \caption{Navier--Stokes, relative $L_2$ error, mean $\pm$ standard deviation. Baselines as reported by \citet{InverseBench}. KPS over 10 instances.}
  \small
%
\begin{tabular}{llc}
\toprule
Method & $N$ & rel.\ $L_2$ $\downarrow$ \\
\midrule
\multicolumn{3}{l}{\emph{published baselines (InverseBench, Table 8, $\times 2$, $\sigma=0$)}} \\
EKI & -- & $0.5770 \pm 0.1380$ \\
DPS-fGSG & -- & $1.6870 \pm 0.1560$ \\
DPS-cGSG & -- & $2.2030 \pm 0.3140$ \\
DPG & -- & $0.3250 \pm 0.1880$ \\
SCG & -- & $0.9080 \pm 0.6000$ \\
EnKG & 2048 & $\bm{0.1200 \pm 0.0850}$ \\
\midrule
\multicolumn{3}{l}{\emph{this work}} \\
KPS-H & 64 & $0.6020 \pm 0.2214$ \\
KPS-H & 128 & $0.4628 \pm 0.2555$ \\
KPS-H & 256 & $0.3717 \pm 0.2626$ \\
KPS-H & 512 & $\underline{0.3132 \pm 0.1836}$ \\
\bottomrule
\end{tabular}

  \label{tab:ibench-ns}
\end{table}

\begin{table}[h!]
  \centering
  \caption{Linear inverse scattering, point accuracy. Baselines as reported by \citet{InverseBench}. KPS mean $\pm$ standard deviation over 100 instances.}
  \small
\begin{tabular}{llcc}
\toprule
Method & $N$ & PSNR $\uparrow$ & SSIM $\uparrow$ \\
\midrule
\multicolumn{4}{l}{\emph{published baselines (InverseBench, Table 3, 360 receivers)}} \\
FISTA-TV & -- & $32.13$ & $0.9790$ \\
DDRM & -- & $32.60$ & $0.9290$ \\
DDNM & -- & $36.38$ & $0.9350$ \\
$\Pi$GDM & -- & $27.93$ & $0.8890$ \\
DPS & -- & $32.06$ & $0.8460$ \\
LGD & -- & $27.90$ & $0.8120$ \\
DiffPIR & -- & $34.24$ & $\underline{0.9880}$ \\
PnP-DM & -- & $33.91$ & $\underline{0.9880}$ \\
DAPS & -- & $34.64$ & $0.9570$ \\
RED-diff & -- & $\underline{36.56}$ & $0.9810$ \\
FPS & -- & $33.24$ & $0.8700$ \\
MCG-diff & -- & $30.94$ & $0.7510$ \\
\midrule
\multicolumn{4}{l}{\emph{this work}} \\
KPS-G & 16 & $\bm{39.52 \pm 2.90}$ & $\bm{0.9962 \pm 0.0023}$ \\
KPS-H & 64 & $20.53 \pm 4.49$ & $0.7649 \pm 0.1382$ \\
KPS-H & 128 & $21.38 \pm 4.92$ & $0.7846 \pm 0.1388$ \\
KPS-H & 256 & $21.80 \pm 5.41$ & $0.7753 \pm 0.1592$ \\
KPS-H & 512 & $21.64 \pm 5.81$ & $0.7559 \pm 0.1663$ \\
\bottomrule
\end{tabular}

  \label{tab:ibench-scatter}
\end{table}

\begin{table}[h]
  \centering
\caption{Black-hole imaging. $\chi^2_{\mathrm{cp}}$ and $\chi^2_{\mathrm{camp}}$ measure the fit to closure phases and closure amplitudes (target 1). The last column counts instances with a diverged ensemble. Baselines as reported by \citet{InverseBench} and \citet{BLADE}.}
\footnotesize
\setlength{\tabcolsep}{3.5pt}
\begin{tabular}{llccccc}
\toprule
Method & $N$ & PSNR $\uparrow$ & \shortstack{blur PSNR\\$f{=}10$ $\uparrow$} & $\chi^2_{\text{cp}}\to 1$ & $\chi^2_{\text{camp}}\to 1$ & failures \\
\midrule
\multicolumn{7}{l}{\emph{published baselines (InverseBench, Table 6, 100\% observation time)}} \\
SMILI & -- & $22.67 \pm 3.13$ & $27.79 \pm 4.02$ & $1.88 \pm 0.95$ & $17.61 \pm 10.30$ & -- \\
EHT-Imaging & -- & $24.28 \pm 3.63$ & $28.57 \pm 4.52$ & $\bm{1.25 \pm 0.25}$ & $1.26 \pm 0.32$ & -- \\
DPS & -- & $25.86 \pm 3.90$ & $32.94 \pm 6.19$ & $8.76 \pm 37.78$ & $5.46 \pm 24.18$ & -- \\
LGD & -- & $21.22 \pm 3.64$ & $26.06 \pm 4.98$ & $13.24 \pm 17.23$ & $13.23 \pm 39.11$ & -- \\
RED-diff & -- & $23.77 \pm 4.13$ & $29.13 \pm 6.22$ & $1.85 \pm 0.94$ & $2.05 \pm 2.36$ & -- \\
PnP-DM & -- & $26.07 \pm 3.70$ & $32.88 \pm 6.02$ & $1.31 \pm 0.20$ & $\underline{1.20 \pm 0.22}$ & -- \\
DAPS & -- & $25.60 \pm 3.64$ & $32.78 \pm 5.68$ & $\underline{1.30 \pm 0.32}$ & $1.23 \pm 0.53$ & -- \\
DiffPIR & -- & $25.01 \pm 4.64$ & $31.86 \pm 6.56$ & $3.27 \pm 1.62$ & $2.97 \pm 1.20$ & -- \\
\midrule
\multicolumn{7}{l}{\textit{BLADE, as reported by \citet{BLADE} (Table 3)}} \\
BLADE (main) & -- & \textbf{31.30} & \underline{36.81} & 2.24 & 1.95 & -- \\
BLADE (diag) & -- & \underline{30.83} & 36.22 & 2.12 & 1.61 & -- \\
\midrule
\multicolumn{7}{l}{\emph{this work, \texttt{eht} measurement model (matches the baselines above)}} \\
KPS-G & 16 & $28.86 \pm 3.72$ & $34.72 \pm 4.86$ & $7.77 \pm 10.16$ & $1.57 \pm 0.84$ & -- \\
KPS-H & 512 & $28.65 \pm 4.28$ & $34.77 \pm 5.64$ & $11.12 \pm 27.85$ & $2.08 \pm 1.56$ & -- \\
\midrule
\multicolumn{7}{l}{\emph{this work, \texttt{vis\_thermal} measurement model (fair comparison between KPS variants)}} \\
KPS-G & 16 & $29.41 \pm 3.57$ & $36.28 \pm 4.70$ & $8.28 \pm 11.38$ & $\bm{1.10 \pm 0.13}$ & -- \\
KPS-H & 64 & $28.45 \pm 4.32$ & $34.53 \pm 6.08$ & $16.33 \pm 29.47$ & $1.65 \pm 0.64$ & 1/100 \\
KPS-H & 128 & $29.17 \pm 4.16$ & $35.62 \pm 5.71$ & $14.01 \pm 28.02$ & $1.34 \pm 0.33$ & 4/100 \\
KPS-H & 256 & $29.37 \pm 4.44$ & $36.08 \pm 6.28$ & $11.13 \pm 23.52$ & $1.45 \pm 1.74$ & 4/100 \\
KPS-H & 512 & $29.57 \pm 4.61$ & $\bm{36.89 \pm 6.62}$ & $10.87 \pm 32.11$ & $1.39 \pm 1.27$ & -- \\
\bottomrule
\end{tabular}

  \label{tab:ibench-bh}
\end{table}

\subsection{Calibration of the posterior} \label{appendice:ibench-metrics}

\begin{figure}[H]
    \centering
    \includegraphics[width=\linewidth]{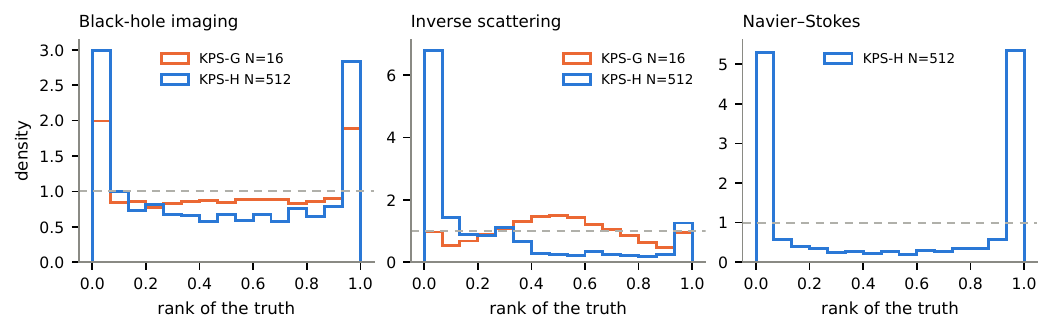}
    \caption{Rank of the truth within the ensemble, pooled over pixels and instances. A flat histogram (dashed) is calibrated. The U shape of KPS-Hybrid indicates under-dispersion.}
    \label{fig:ibench-rankhist}
\end{figure}

\begin{figure}[H]
    \centering
    \includegraphics[width=\linewidth]{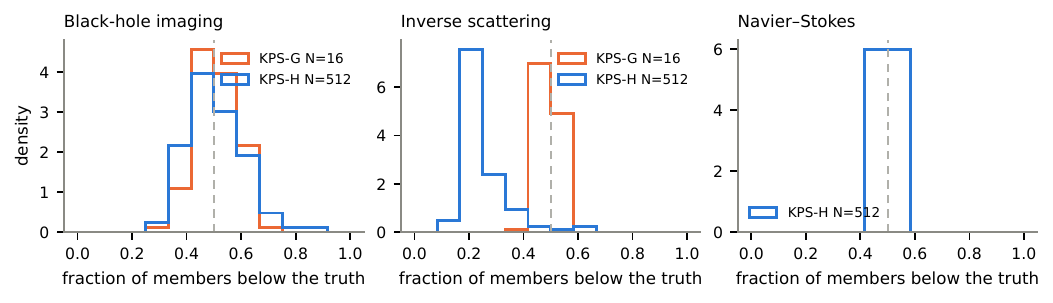}
    \caption{Fraction of ensemble particles below the truth. An unbiased posterior concentrates at $0.5$ (dashed). A shift indicates bias, which the rank histogram of Figure~\ref{fig:ibench-rankhist} mixes with dispersion.}
    \label{fig:ibench-bias}
\end{figure}
\newpage
\begin{table}[H]
  \centering
    \caption{Posterior metrics, median is reported over test instances with associated [interquartile range] to filter out outliers encountered in diverging runs. Particle RMSE (mean error of individual particles), skill (error of the ensemble mean) and CRPS measure accuracy. Spread-skill ratio (target 1) and 90\% coverage (target 0.9) measure calibration.}
    \footnotesize
\begin{tabular}{llccccc}
\toprule
Method & $N$ & \shortstack{particle\\RMSE $\downarrow$} & \shortstack{skill\\$\downarrow$} & \shortstack{CRPS\\$\downarrow$} & \shortstack{spread-skill\\ratio $\to 1$} & \shortstack{90\% coverage\\$\to 0.9$} \\
\midrule
\multicolumn{7}{l}{\itshape Black-hole imaging, \texttt{vis\_thermal} measurement model} \\
\shortstack[l]{KPS-G\\\strut} & \shortstack{16\\\strut} & \shortstack{0.728\\{\tiny[0.567,\,0.851]}} & \shortstack{0.533\\{\tiny[0.441,\,0.669]}} & \shortstack{0.0158\\{\tiny[0.0136,\,0.0199]}} & \shortstack{0.940\\{\tiny[0.825,\,1.067]}} & \shortstack{0.804\\{\tiny[0.706,\,0.885]}} \\
\shortstack[l]{KPS-H\\\strut} & \shortstack{64\\\strut} & \shortstack{0.348\\{\tiny[0.271,\,0.644]}} & \shortstack{0.348\\{\tiny[0.270,\,0.643]}} & \shortstack{0.0179\\{\tiny[0.0115,\,0.0291]}} & \shortstack{0.068\\{\tiny[0.039,\,0.085]}} & \shortstack{0.198\\{\tiny[0.131,\,0.296]}} \\
\shortstack[l]{KPS-H\\\strut} & \shortstack{128\\\strut} & \shortstack{0.323\\{\tiny[0.251,\,0.504]}} & \shortstack{0.320\\{\tiny[0.249,\,0.503]}} & \shortstack{0.0158\\{\tiny[0.0097,\,0.0266]}} & \shortstack{0.118\\{\tiny[0.082,\,0.146]}} & \shortstack{0.316\\{\tiny[0.223,\,0.475]}} \\
\shortstack[l]{KPS-H\\\strut} & \shortstack{256\\\strut} & \shortstack{0.332\\{\tiny[0.265,\,0.537]}} & \shortstack{0.325\\{\tiny[0.258,\,0.531]}} & \shortstack{0.0132\\{\tiny[0.0091,\,0.0226]}} & \shortstack{0.206\\{\tiny[0.146,\,0.275]}} & \shortstack{0.554\\{\tiny[0.402,\,0.690]}} \\
\shortstack[l]{KPS-H\\\strut} & \shortstack{512\\\strut} & \shortstack{0.339\\{\tiny[0.261,\,0.574]}} & \shortstack{0.327\\{\tiny[0.236,\,0.535]}} & \shortstack{0.0130\\{\tiny[0.0084,\,0.0204]}} & \shortstack{0.361\\{\tiny[0.236,\,0.448]}} & \shortstack{0.672\\{\tiny[0.539,\,0.781]}} \\
\midrule
\multicolumn{7}{l}{\itshape Black-hole imaging, \texttt{eht} measurement model} \\
\shortstack[l]{KPS-G\\\strut} & \shortstack{16\\\strut} & \shortstack{0.723\\{\tiny[0.579,\,0.882]}} & \shortstack{0.538\\{\tiny[0.446,\,0.700]}} & \shortstack{0.0180\\{\tiny[0.0138,\,0.0232]}} & \shortstack{0.946\\{\tiny[0.847,\,1.076]}} & \shortstack{0.780\\{\tiny[0.636,\,0.882]}} \\
\shortstack[l]{KPS-H\\\strut} & \shortstack{512\\\strut} & \shortstack{0.472\\{\tiny[0.387,\,0.612]}} & \shortstack{0.424\\{\tiny[0.323,\,0.552]}} & \shortstack{0.0163\\{\tiny[0.0101,\,0.0277]}} & \shortstack{0.521\\{\tiny[0.414,\,0.661]}} & \shortstack{0.694\\{\tiny[0.594,\,0.792]}} \\
\midrule
\multicolumn{7}{l}{\itshape Inverse scattering} \\
\shortstack[l]{KPS-G\\\strut} & \shortstack{16\\\strut} & \shortstack{0.035\\{\tiny[0.032,\,0.038]}} & \shortstack{0.028\\{\tiny[0.025,\,0.031]}} & \shortstack{0.0026\\{\tiny[0.0017,\,0.0036]}} & \shortstack{0.791\\{\tiny[0.766,\,0.826]}} & \shortstack{0.892\\{\tiny[0.857,\,0.930]}} \\
\shortstack[l]{KPS-H\\\strut} & \shortstack{64\\\strut} & \shortstack{0.348\\{\tiny[0.276,\,0.388]}} & \shortstack{0.347\\{\tiny[0.275,\,0.387]}} & \shortstack{0.0475\\{\tiny[0.0259,\,0.0663]}} & \shortstack{0.054\\{\tiny[0.051,\,0.062]}} & \shortstack{0.051\\{\tiny[0.030,\,0.547]}} \\
\shortstack[l]{KPS-H\\\strut} & \shortstack{128\\\strut} & \shortstack{0.320\\{\tiny[0.247,\,0.363]}} & \shortstack{0.319\\{\tiny[0.246,\,0.361]}} & \shortstack{0.0424\\{\tiny[0.0220,\,0.0580]}} & \shortstack{0.111\\{\tiny[0.099,\,0.136]}} & \shortstack{0.078\\{\tiny[0.060,\,0.508]}} \\
\shortstack[l]{KPS-H\\\strut} & \shortstack{256\\\strut} & \shortstack{0.306\\{\tiny[0.224,\,0.365]}} & \shortstack{0.298\\{\tiny[0.217,\,0.345]}} & \shortstack{0.0365\\{\tiny[0.0181,\,0.0580]}} & \shortstack{0.273\\{\tiny[0.230,\,0.378]}} & \shortstack{0.171\\{\tiny[0.111,\,0.698]}} \\
\shortstack[l]{KPS-H\\\strut} & \shortstack{512\\\strut} & \shortstack{0.332\\{\tiny[0.237,\,0.381]}} & \shortstack{0.289\\{\tiny[0.215,\,0.328]}} & \shortstack{0.0331\\{\tiny[0.0168,\,0.0468]}} & \shortstack{0.502\\{\tiny[0.446,\,0.609]}} & \shortstack{0.312\\{\tiny[0.199,\,0.887]}} \\
\midrule
\multicolumn{7}{l}{\itshape Navier--Stokes} \\
\shortstack[l]{KPS-H\\\strut} & \shortstack{64\\\strut} & \shortstack{0.484\\{\tiny[0.426,\,0.810]}} & \shortstack{0.484\\{\tiny[0.426,\,0.810]}} & \shortstack{1.7155\\{\tiny[1.5107,\,3.1898]}} & \shortstack{0.042\\{\tiny[0.025,\,0.048]}} & \shortstack{0.068\\{\tiny[0.035,\,0.080]}} \\
\shortstack[l]{KPS-H\\\strut} & \shortstack{128\\\strut} & \shortstack{0.362\\{\tiny[0.300,\,0.579]}} & \shortstack{0.361\\{\tiny[0.299,\,0.578]}} & \shortstack{1.2500\\{\tiny[0.9959,\,2.0695]}} & \shortstack{0.092\\{\tiny[0.064,\,0.114]}} & \shortstack{0.147\\{\tiny[0.100,\,0.179]}} \\
\shortstack[l]{KPS-H\\\strut} & \shortstack{256\\\strut} & \shortstack{0.274\\{\tiny[0.194,\,0.531]}} & \shortstack{0.269\\{\tiny[0.190,\,0.528]}} & \shortstack{0.8959\\{\tiny[0.6164,\,1.8787]}} & \shortstack{0.217\\{\tiny[0.178,\,0.258]}} & \shortstack{0.283\\{\tiny[0.244,\,0.312]}} \\
\shortstack[l]{KPS-H\\\strut} & \shortstack{512\\\strut} & \shortstack{0.245\\{\tiny[0.184,\,0.440]}} & \shortstack{0.239\\{\tiny[0.177,\,0.431]}} & \shortstack{0.7628\\{\tiny[0.5517,\,1.5378]}} & \shortstack{0.245\\{\tiny[0.207,\,0.284]}} & \shortstack{0.330\\{\tiny[0.279,\,0.371]}} \\
\bottomrule
\end{tabular}

  \label{tab:ibench-posterior}
\end{table}

\subsubsection{Varying noise model in black-hole imaging task}
\label{app:noise_model}

The black-hole operator admits two noise models. \texttt{vis\_thermal} perturbs the visibilities with thermal noise only and is differentiable. \texttt{eht} also applies per-station gain and phase errors through ehtim and is not. We report both because they answer different questions. \texttt{vis\_thermal} is the only setting in which KPS-G and KPS-H can be compared on equal terms, since KPS-G needs a Jacobian of the forward map. \texttt{eht} is the model under which the published baselines are evaluated, so it gives the fairer external comparison, but it leaves KPS-G inapplicable in its usual form.

\begin{figure}[H]\centering
\includegraphics[width=.8\linewidth]{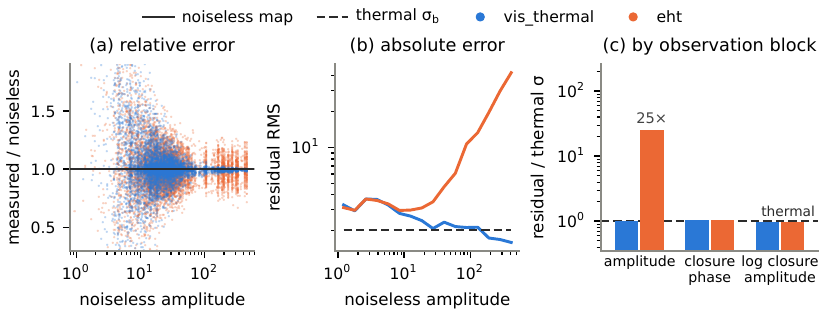}
\caption{Comparison of the two noise models on the black-hole forward map, over 10 test states and 32 realisations of each. The noiseless map is identical in both, so only the corruption differs. In \textbf{(a)} the \texttt{vis\_thermal} error is additive and vanishes relative to large amplitudes, while the \texttt{eht} error is multiplicative and holds a band of about 11\% set by the station gains. Panel \textbf{(b)} shows the same in absolute terms, with \texttt{vis\_thermal} flat at the thermal $\sigma_b$ and \texttt{eht} growing in proportion to the amplitude. Panel \textbf{(c)} shows that the excess is confined to the amplitude block, at 25 times thermal, while closure phase and log closure amplitude are indistinguishable at 1 times, because closures cancel station gains and phases by construction. The amplitude block is 47\% of the observation vector that KPS regresses on.}\label{fig:noise-models}
\end{figure}

We therefore run KPS-G in a third configuration that acts as a misspecification test. The observation, the ensemble simulator, $\Sigma_y$ and the innovation all come from eht, and only the Jacobian is taken from \texttt{vis\_thermal}. The two modes share the same noiseless forward map, with relative $L_2$ of $0$ on all seven observation blocks. That makes the substituted Jacobian exact on the closure blocks, where station gains cancel by construction. On the visibility amplitudes it is approximate (Figure \ref{fig:noise-models}), since the realised gains scale the map by about $1.05 \pm 0.11$. The configuration therefore asks whether KPS-G still works when its gradient comes from a likelihood of the right form that misses the gain realisation.

\begin{figure}[H]\centering
\includegraphics[width=.8\linewidth]{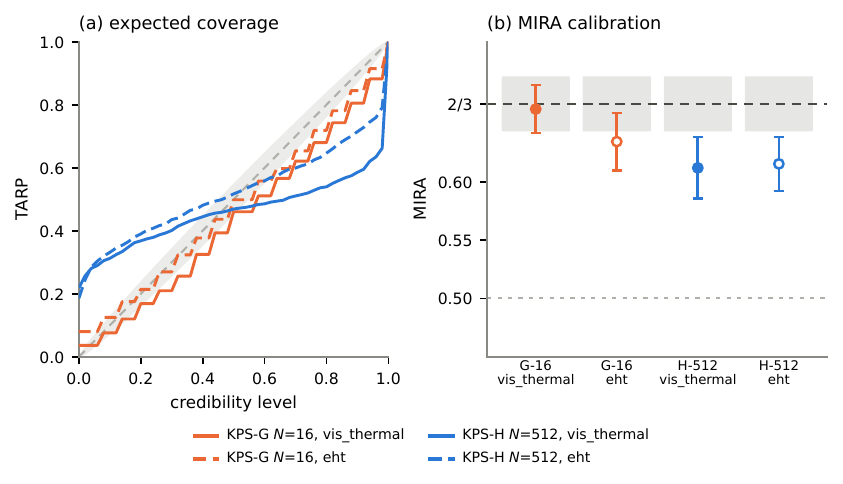}
\caption{Calibration of KPS-G and KPS-H under both noise models, over 100 instances. Panel \textbf{(a)} shows TARP expected coverage, where a curve above the diagonal is over-dispersed and one below is over-confident. The grey band is the binomial one-sigma spread at 100 instances. Panel \textbf{(b)} shows MIRA, where $2/3$ is the calibrated value and $1/2$ indicates an ensemble unrelated to the truth. Error bars are the standard deviation over MIRA runs, and the grey band is the spread expected at 100 ground truths. Under \texttt{eht} the MIRA score of KPS-G falls by $0.028 \pm 0.006$ in a paired comparison, while KPS-H is unchanged at $+0.003 \pm 0.007$.}\label{fig:calib-noise-models}
\end{figure}

\subsection{Calibration of the posterior predictive} \label{appendice:ibench-ppc}

Pushing each member back through the simulator gives $y^{(i)} = \mathcal{A}(x^{(i)}, \eta^{(i)})$ and turns the same diagnostics into a check in observation space, at one simulation per sample. This asks whether the ensemble reproduces the observation it was conditioned on, which is weaker than calibration in $x$ but is the part a scientist can verify without the truth.

\begin{figure}[H]
    \centering
    \includegraphics[width=\linewidth]{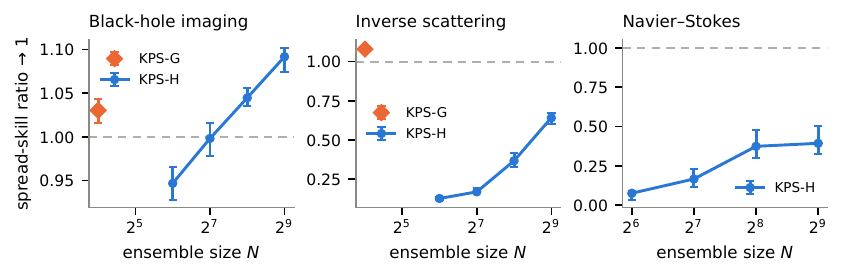}
    \caption{Spread-skill ratio of the posterior predictive $y^{(i)} = \mathcal{A}(x^{(i)}, \eta^{(i)})$ against ensemble size. 1 (dashed) is calibrated. KPS-Gradient is close to calibrated at $N = 16$. KPS-Hybrid improves with $N$ and slightly overshoots on black-hole imaging. Compare the same ratio on $x$ in Table~\ref{tab:ibench-posterior}.}
    \label{fig:ibench-ppc}
\end{figure}

\clearpage
\section{Galleries} \label{appendice:ibench-galleries}

\subsection{Effect of the ensemble size} \label{appendice:ibench-growth}

\begin{figure}[H]
    \centering
    \includegraphics[width=\linewidth,height=0.86\textheight,keepaspectratio]%
      {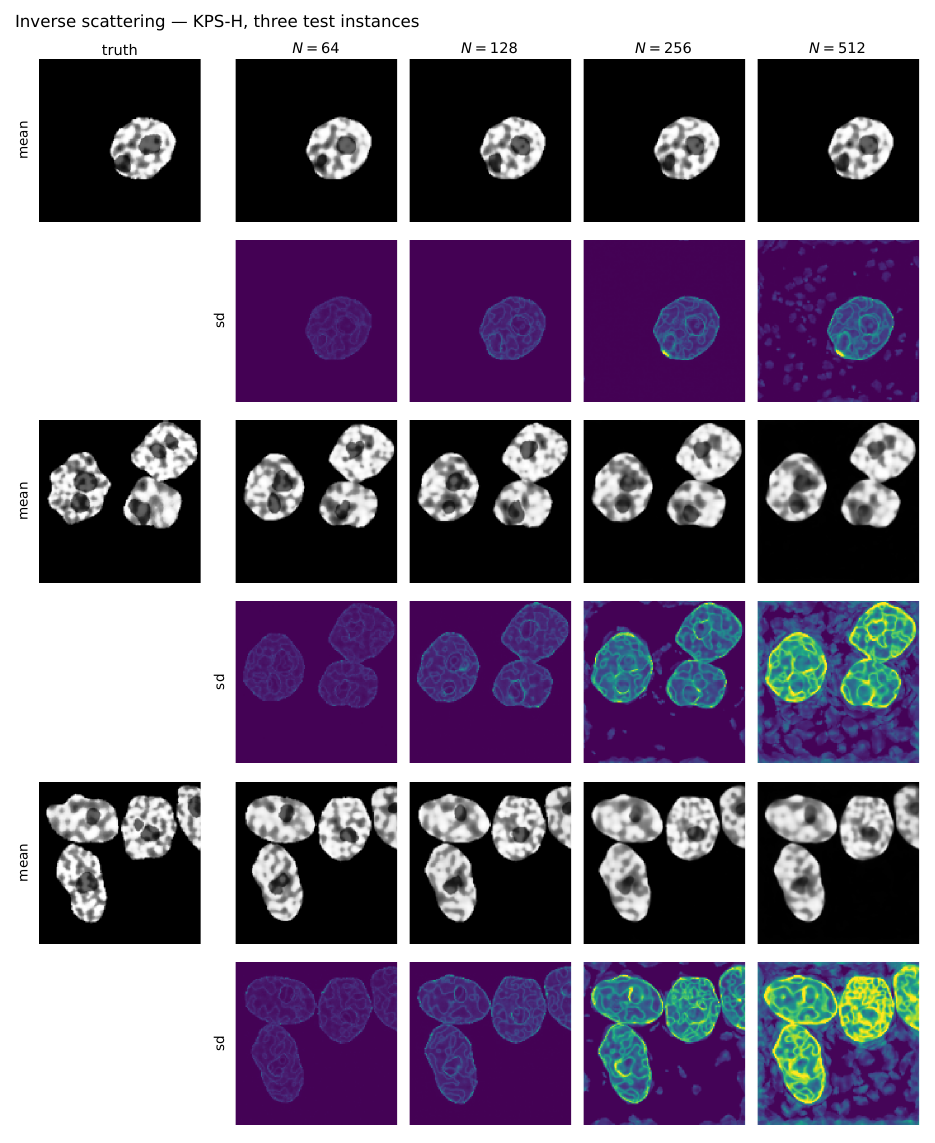}
      \caption{Effect of the ensemble size on KPS-Hybrid, linear inverse scattering. For three test instances: truth, then posterior mean (top) and standard deviation (bottom) for $N = 64$ to $512$. The mean barely changes while the spread grows with $N$.}
    \label{fig:ibench-growth-scatter}
\end{figure}
\clearpage

\begin{figure}[H]
    \centering
    \includegraphics[width=\linewidth,height=0.86\textheight,keepaspectratio]%
      {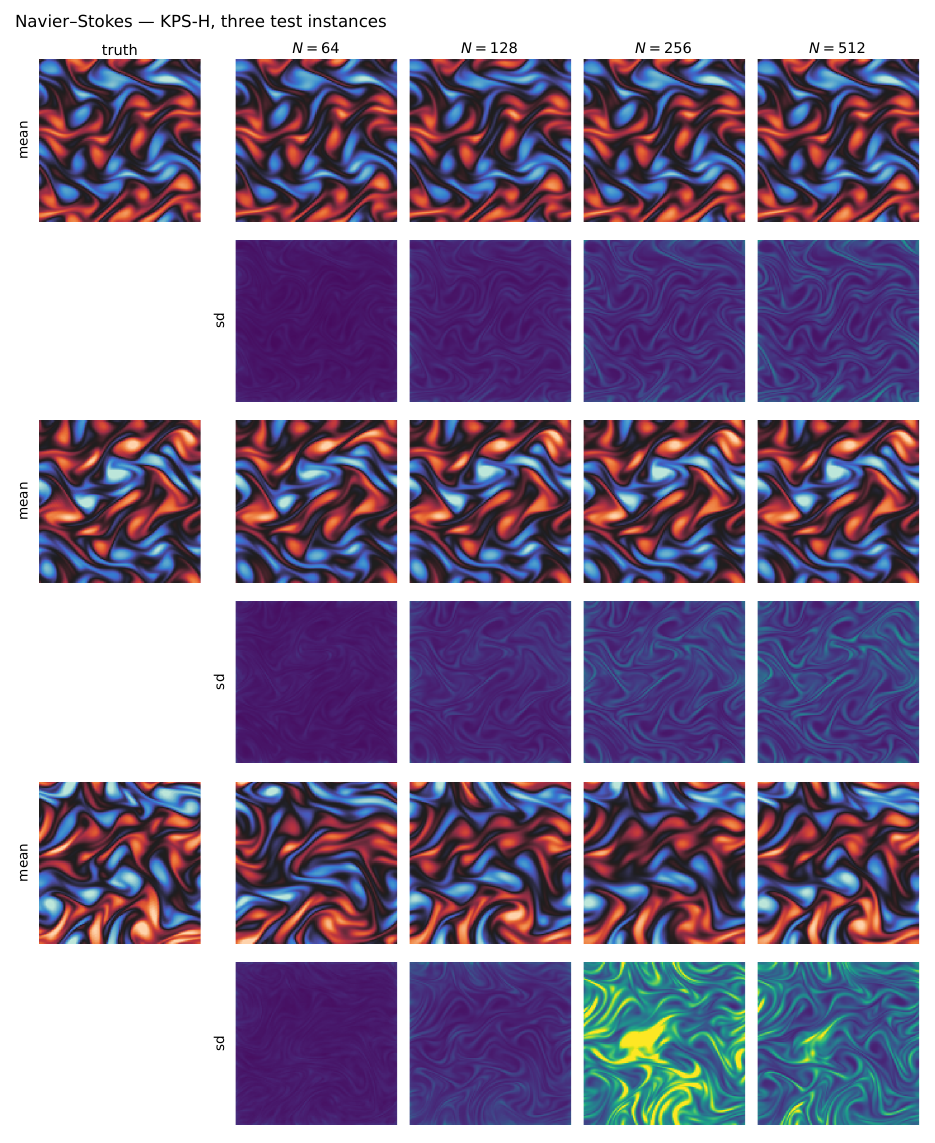}
    \caption{As Figure~\ref{fig:ibench-growth-scatter}, for Navier-Stokes.}
    \label{fig:ibench-growth-ns}
\end{figure}
\clearpage

\begin{figure}[H]
    \centering
    \includegraphics[width=\linewidth,height=0.86\textheight,keepaspectratio]%
      {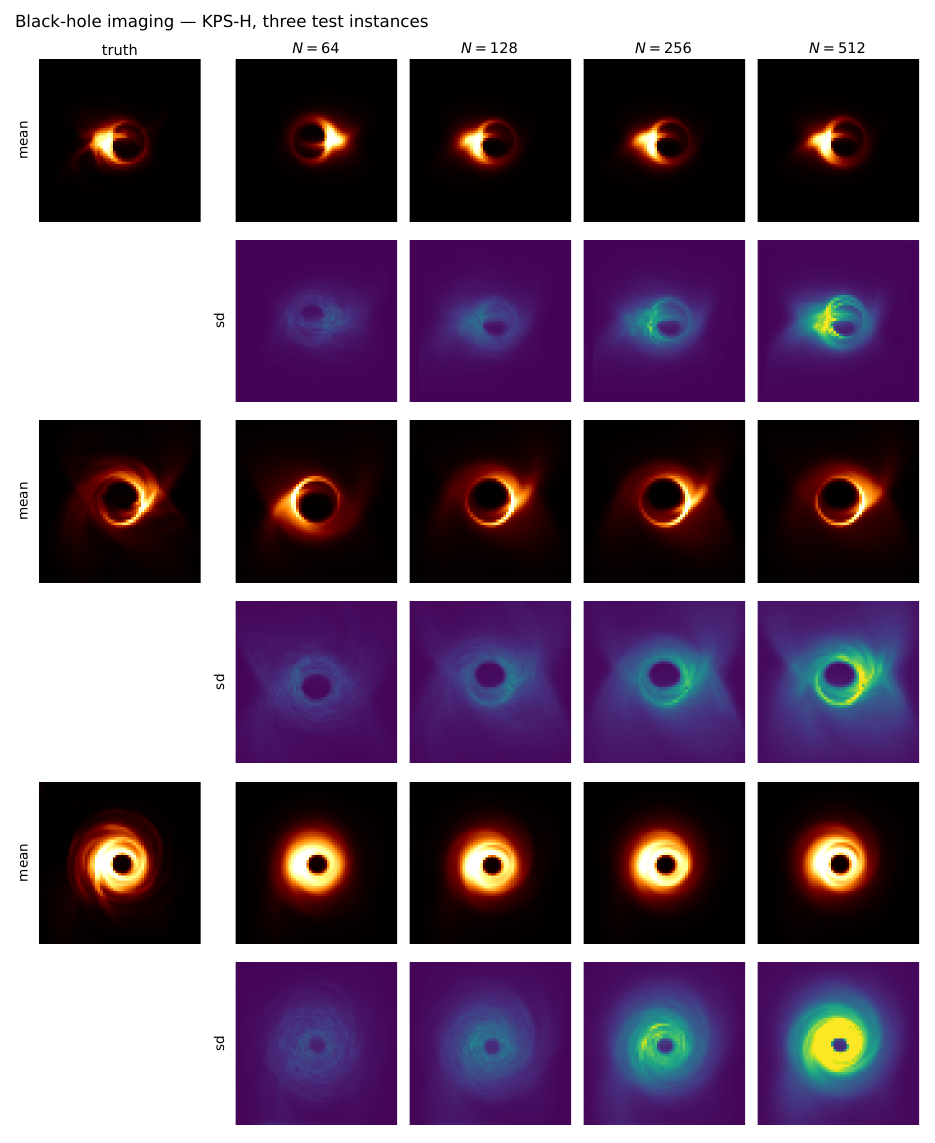}
    \caption{As Figure~\ref{fig:ibench-growth-scatter}, for black-hole imaging.}
    \label{fig:ibench-growth-bh}
\end{figure}
\clearpage

\subsection{Posterior samples} \label{appendice:ibench-instances}

\begin{figure}[H]
    \centering
    \includegraphics[width=\linewidth,height=0.42\textheight,keepaspectratio]%
      {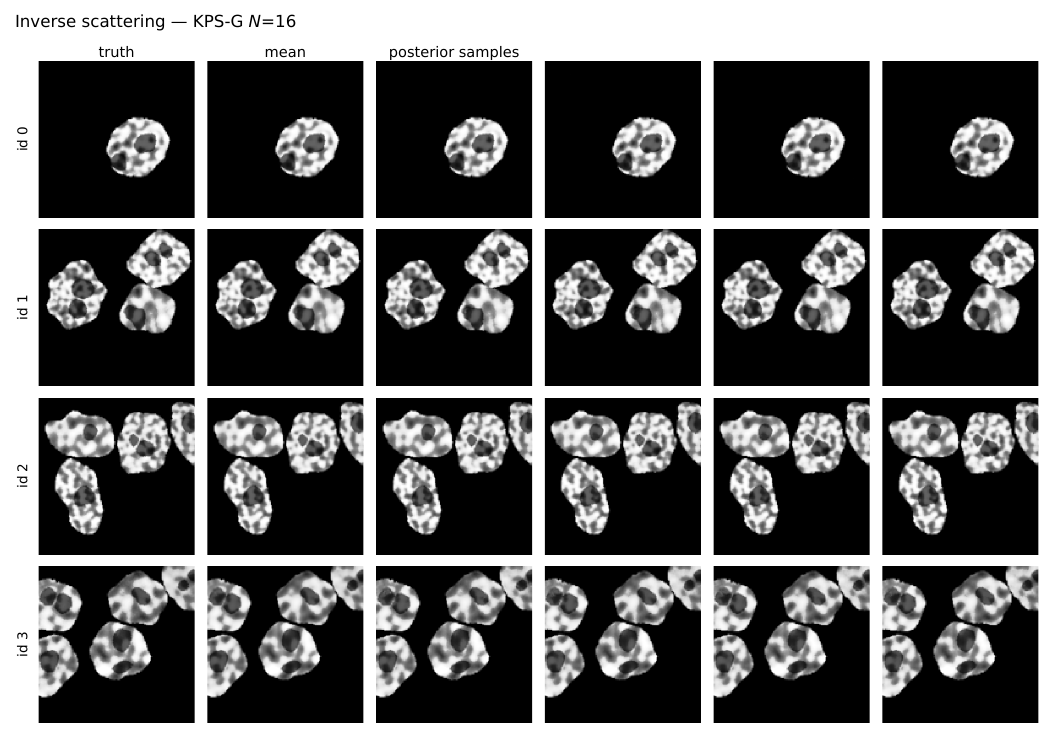}
      \caption{Posterior samples of KPS-Gradient ($N = 16$) on linear inverse scattering. Each row is a test instance: truth, posterior mean, then four ensemble members.}
    \label{fig:ibench-inst-scatter-g}
\end{figure}

\begin{figure}[H]
    \centering
    \includegraphics[width=\linewidth,height=0.42\textheight,keepaspectratio]%
      {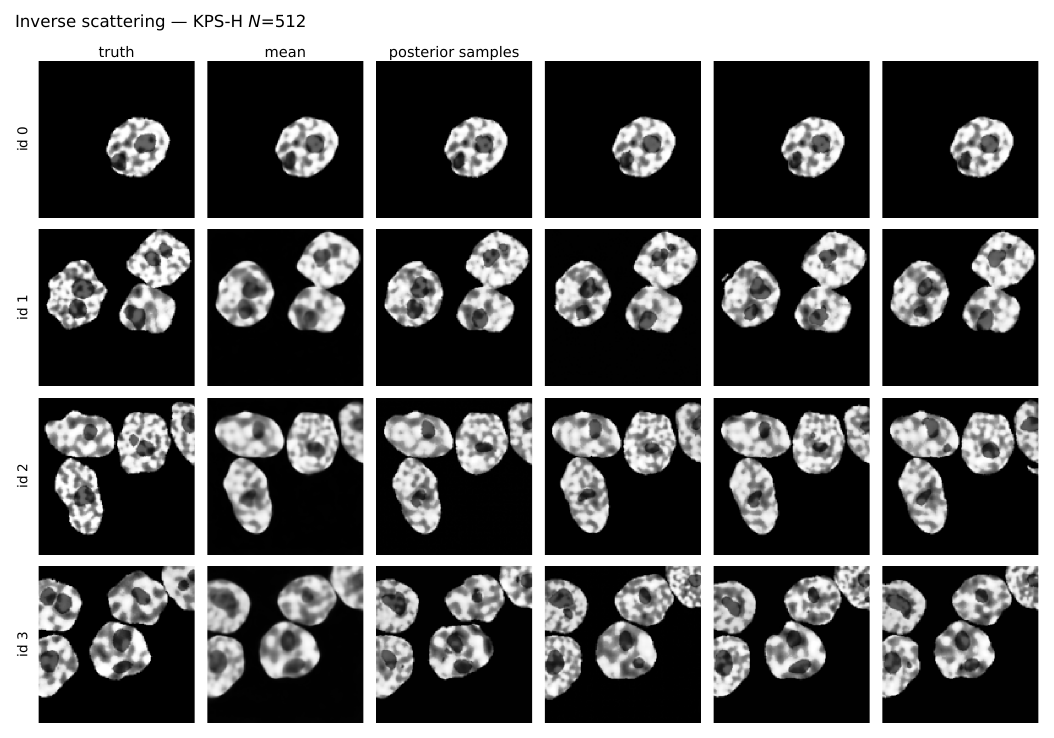}
      \caption{As Figure~\ref{fig:ibench-inst-scatter-g}, KPS-Hybrid ($N = 512$).}
    \label{fig:ibench-inst-scatter-h}
\end{figure}

\begin{figure}[H]
    \centering
    \includegraphics[width=\linewidth,height=0.42\textheight,keepaspectratio]%
      {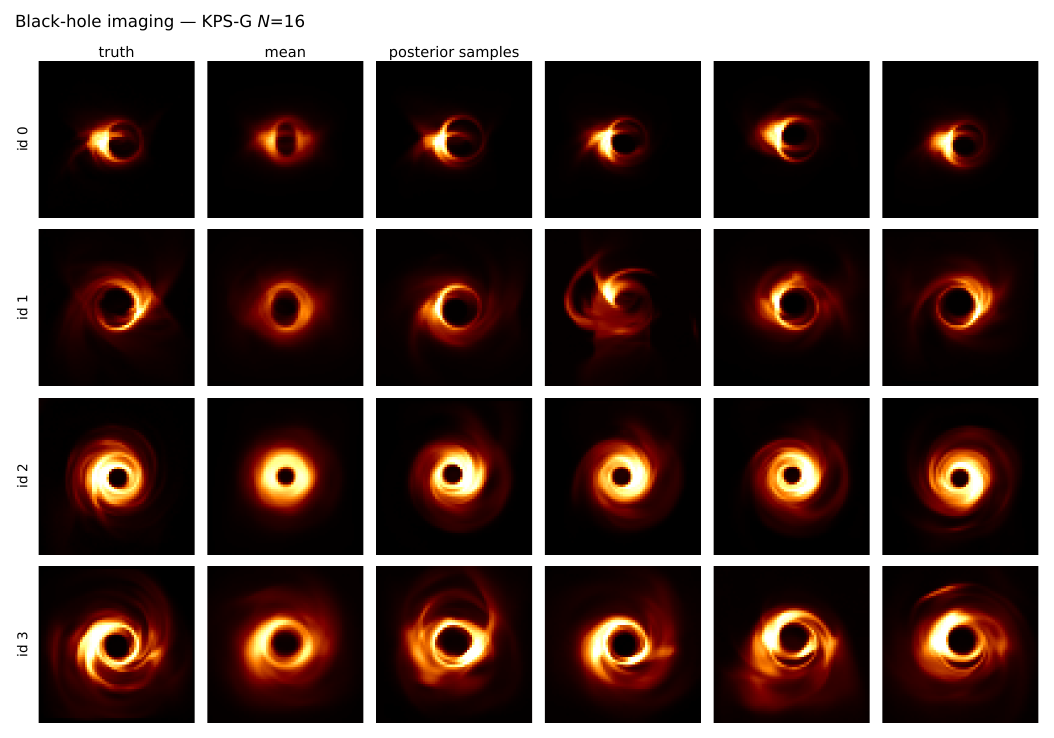}
    \caption{As Figure~\ref{fig:ibench-inst-scatter-g}, black-hole imaging, KPS-Gradient ($N = 16$).}
    \label{fig:ibench-inst-bh-g}
\end{figure}

\begin{figure}[H]
    \centering
    \includegraphics[width=\linewidth,height=0.42\textheight,keepaspectratio]%
      {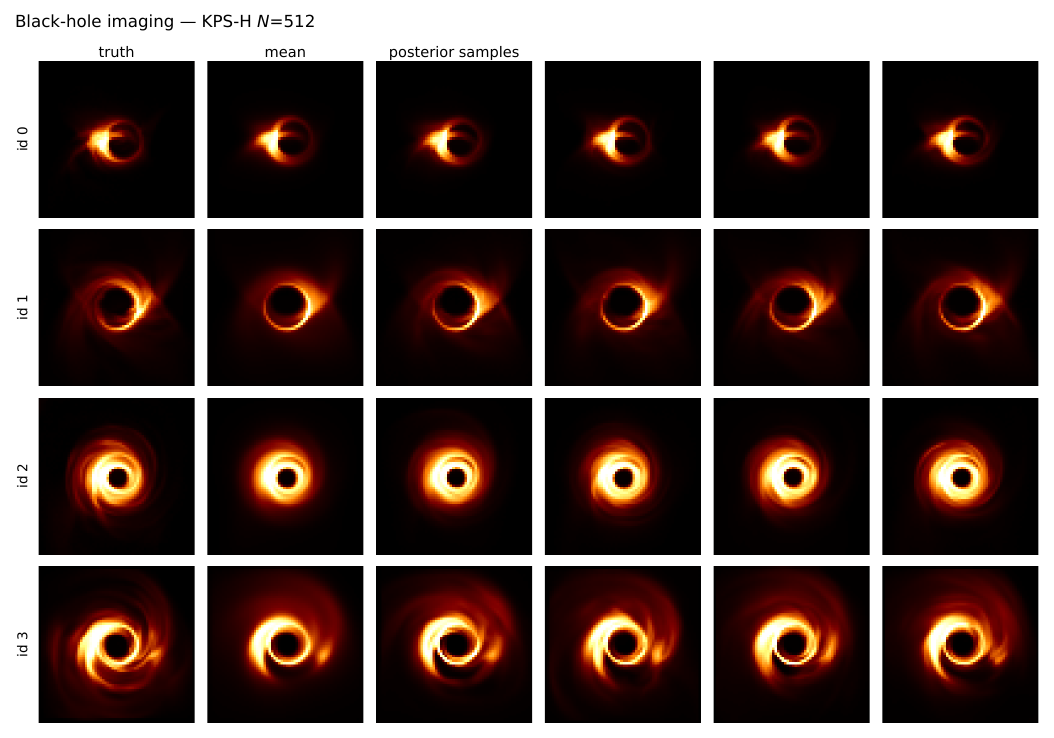}
    \caption{As Figure~\ref{fig:ibench-inst-scatter-g}, black-hole imaging, KPS-Hybrid ($N = 512$).}
    \label{fig:ibench-inst-bh-h}
\end{figure}

\begin{figure}[H]
    \centering
    \includegraphics[width=\linewidth,height=0.86\textheight,keepaspectratio]%
      {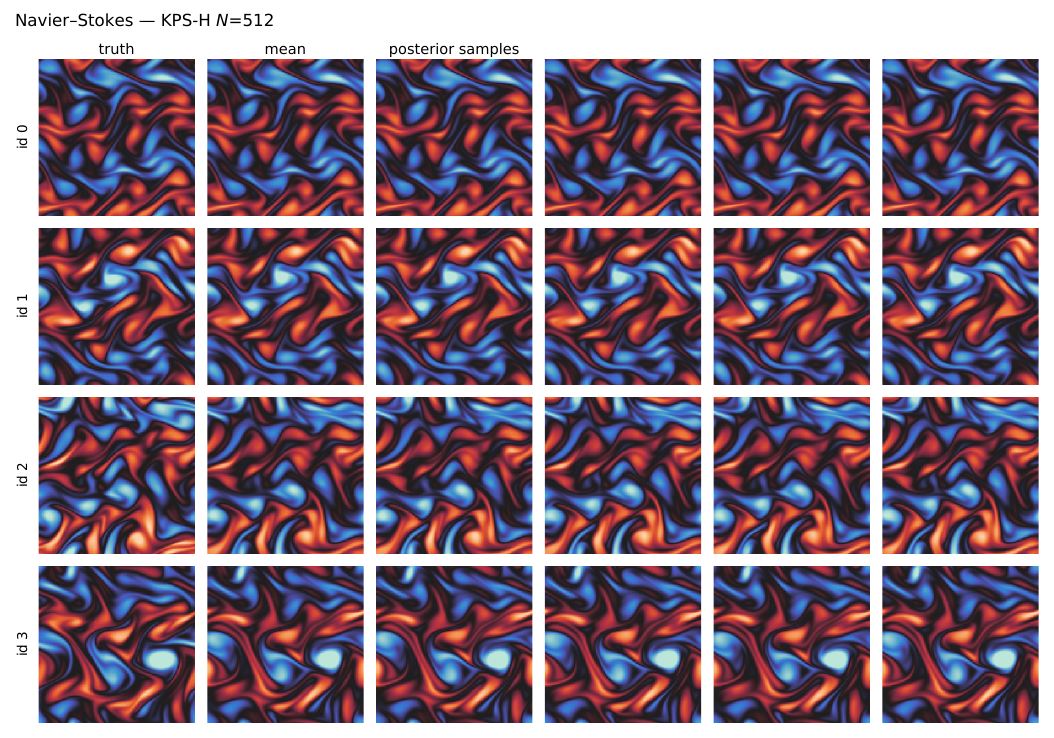}
    \caption{As Figure~\ref{fig:ibench-inst-scatter-g}, Navier--Stokes, KPS-Hybrid ($N = 512$).}
    \label{fig:ibench-inst-ns-h}
\end{figure}
\clearpage

\section{Latent diffusion galleries} \label{appendice:latent-galleries}
\begin{figure}[H]
    \centering
    \includegraphics[width=\linewidth,height=0.93\textheight,keepaspectratio]%
      {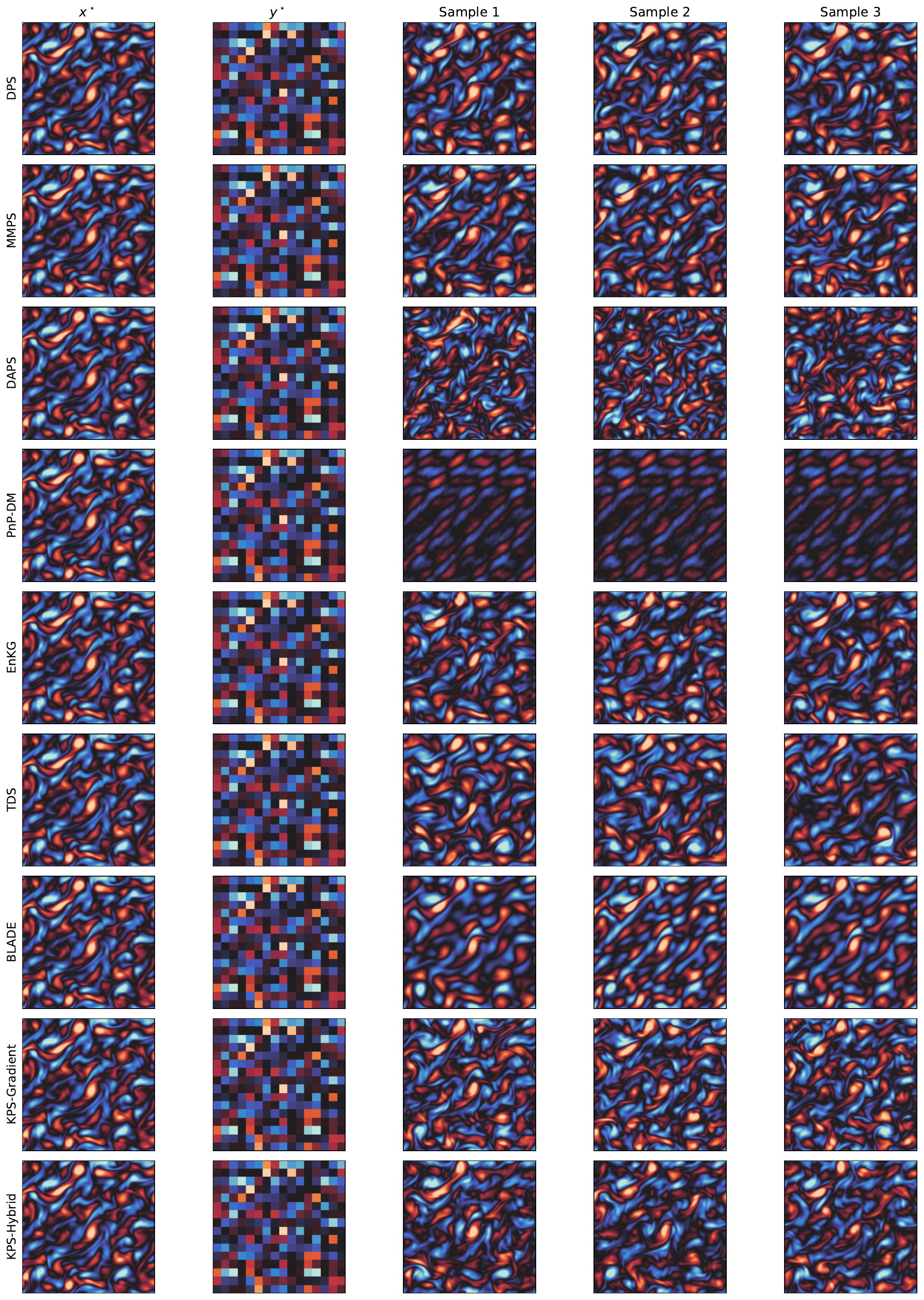}
    \caption{All methods on the latent diffusion task, test instance 11. Each row is a method: truth $x^\star$, observation $y^\star$, then three decoded posterior samples.}
    \label{fig:latent-gallery-3}
\end{figure}

\begin{figure}[H]
    \centering
    \includegraphics[width=\linewidth,height=0.93\textheight,keepaspectratio]%
      {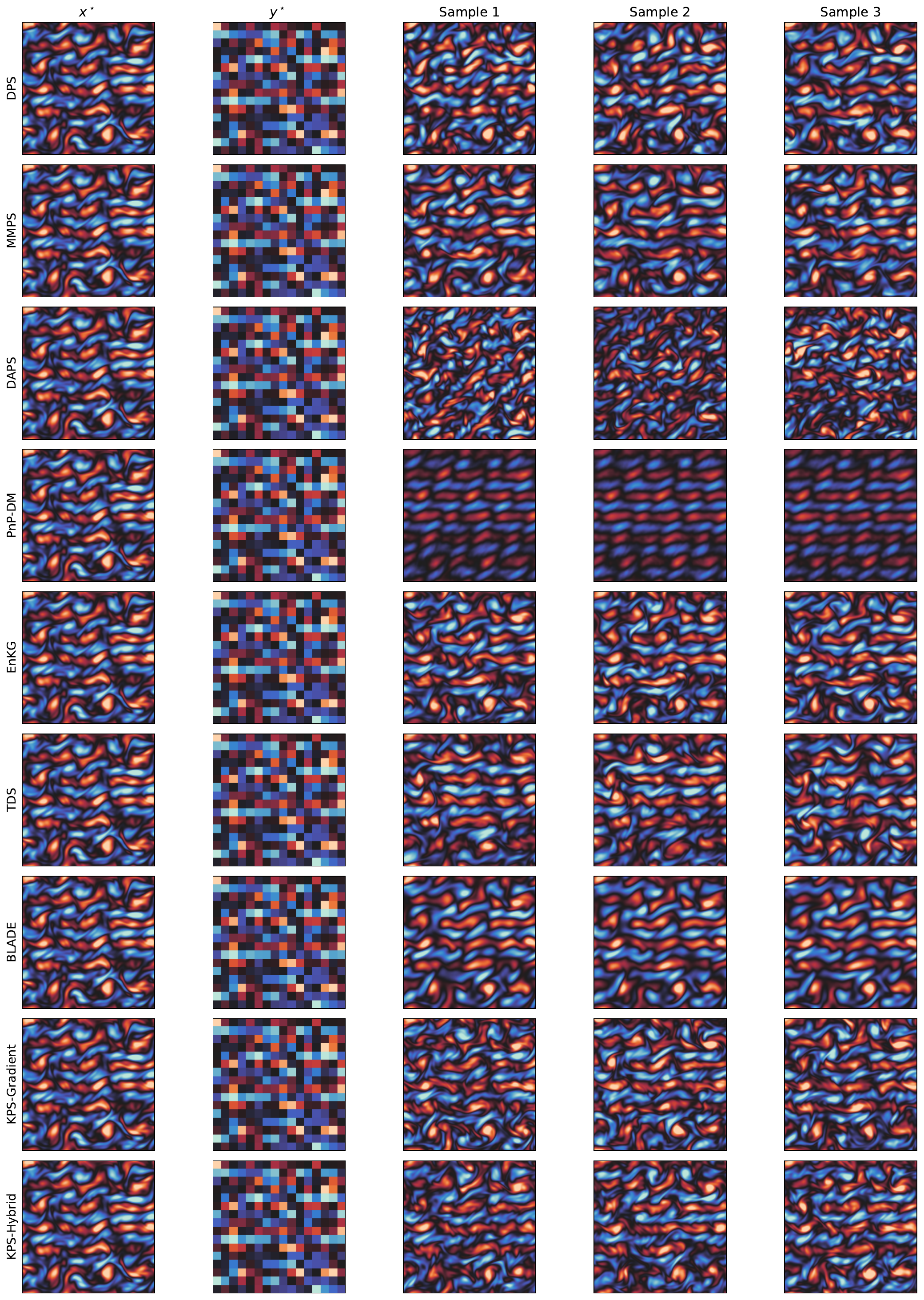}
    \caption{As Figure~\ref{fig:latent-gallery-3}, instance 15.}
    \label{fig:latent-gallery-8}
\end{figure}

\begin{figure}[H]
    \centering
    \includegraphics[width=\linewidth,height=0.93\textheight,keepaspectratio]%
      {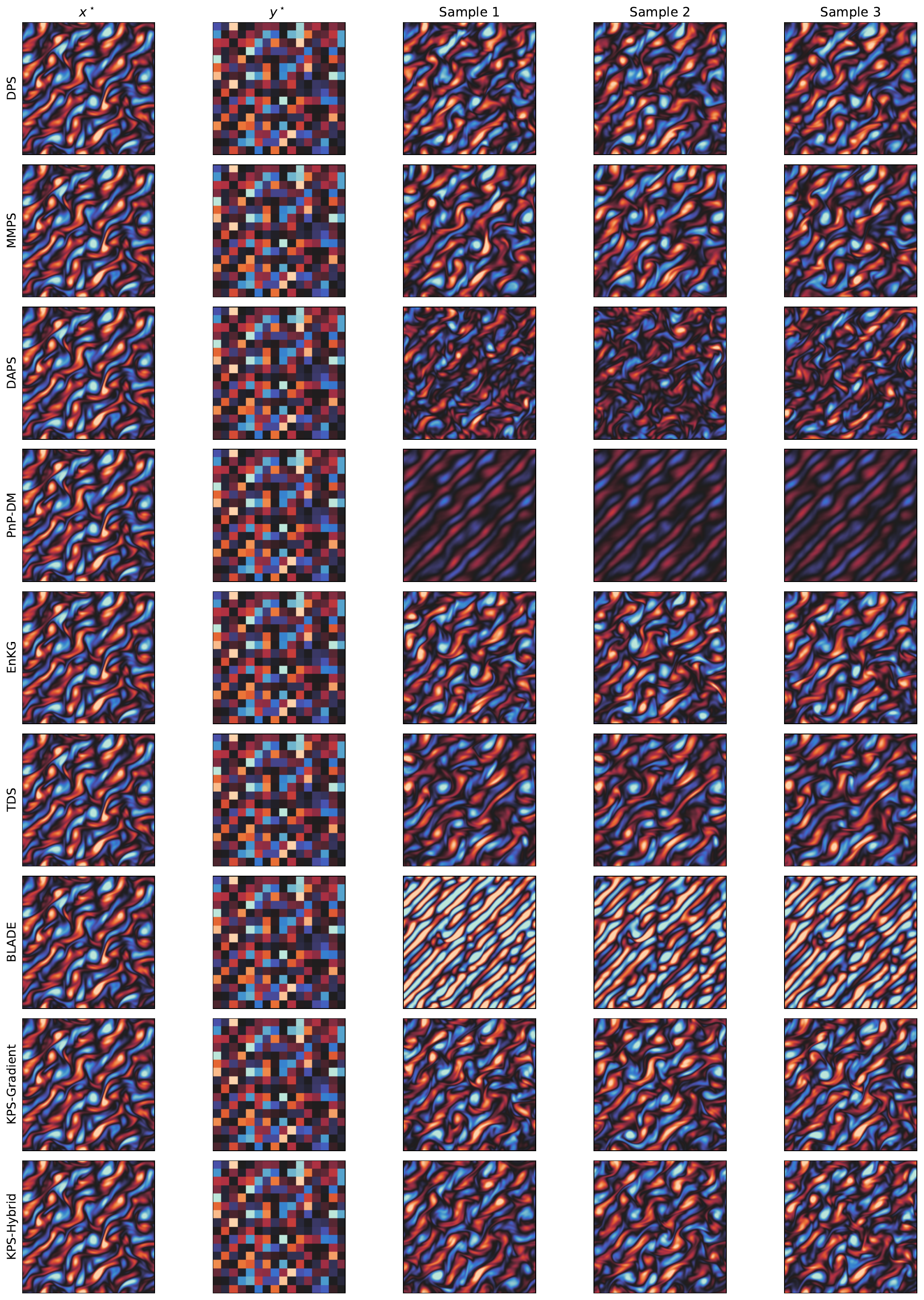}
    \caption{As Figure~\ref{fig:latent-gallery-3}, instance 17.}
    \label{fig:latent-gallery-9}
\end{figure}

\begin{figure}[H]
    \centering
    \includegraphics[width=\linewidth,height=0.93\textheight,keepaspectratio]%
      {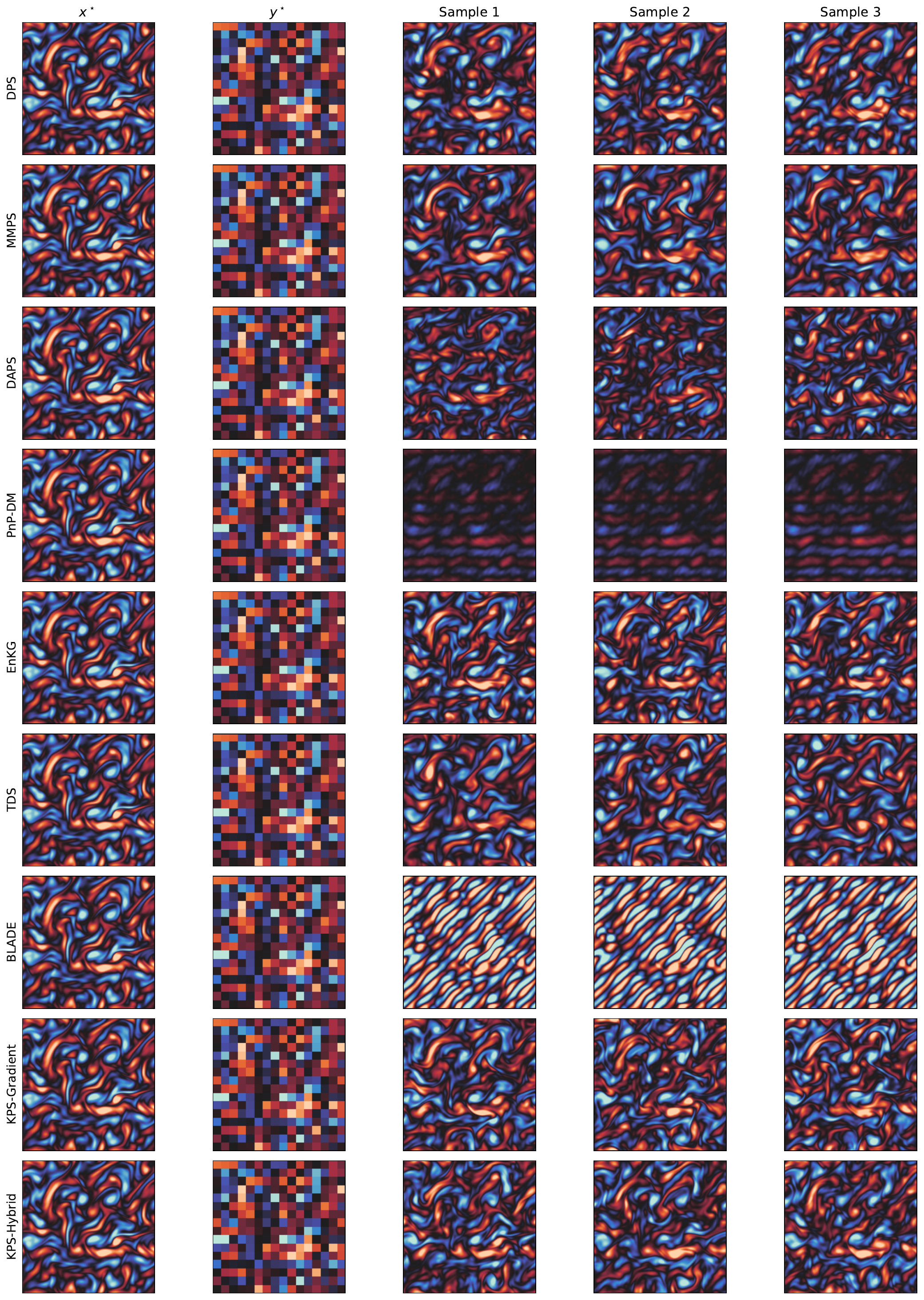}
    \caption{As Figure~\ref{fig:latent-gallery-3}, instance 41.}
    \label{fig:latent-gallery-10}
\end{figure}

\newpage
\section{Details on baseline methods} \label{appendice:baselines}
In the experiments (Section \ref{section: experiments}), we compare our method with other training-free posterior sampling algorithms. We describe these methods below following the framework of Section \ref{section: diffusion models}, but considering a simplified forward model corresponding to the setting for which these methods were designed:
\begin{equation} \label{eq:forward_model_baselines}
    y = \mathcal{A}(x) + \varepsilon, \varepsilon \sim \mathcal{N}(0, \Sigma_{y}).
\end{equation}

\subsection{Diffusion Posterior Sampling (DPS) \citep{DPS}}

Diffusion Posterior Sampling (DPS) is one of the most widely used posterior sampling algorithms, notably due to its simplicity. It is based on the approximation of the denoising posterior $p(x \mid x_{t})$ by a Dirac centered at the conditional expectation $\bb{E}[x \mid  x_t]$, which yields the following approximation for the likelihood score
\begin{equation} \label{eq:DPS_approx}
    \nabla_{x_{t}} \log p(y \mid x_{t}) \approx \nabla_{x_{t}} \log p(y \mid \bb{E}[x \mid x_t]) \propto -\frac{1}{2} \nabla_{x_{t}}\lVert y - \mathcal{A}(\bb{E}[x \mid x_t]) \rVert_{\Sigma_{y}}^{2}.
\end{equation}
The conditional expectation can be directly obtained from the denoiser, allowing the approximation of \Eqref{eq:DPS_approx} to be computed by automatic differentiation. With a sufficient number of iterations to solve \Eqref{eq:generative_SDE}, DPS produces samples that are consistent with the observation. However, as observed in the work \citet{MAP_DPS}, DPS tends to concentrate on the modes, resulting in poorly calibrated posterior samples.


    
    
    
    
        
        
        
        
        
        
        

        

\subsection{Moment Matching Posterior Sampling (MMPS) \citep{MMPS}}
\label{appendices:MMPS}
The Moment Matching Posterior Sampling algorithm (MMPS) relies on a more refined approximation of the denoising posterior $p(x \mid x_{t})$, namely a Gaussian with mean $\bb{E}[x \mid x_t]$ and covariance $\bb{V}[x\mid x_t]$. Under this approximation, and assuming that the derivative of $\bb{V}[x \mid x_t]$ with respect to $x_{t}$ is negligible, the likelihood score of \Eqref{eq:likelihood_intractable} can be approximated as
\begin{equation} \label{eq:MMPS_approx}
    \nabla_{x_{t}} \log p(y \mid x_{t}) \approx \nabla_{x_{t}}^{\top}\bb{E}[x \mid x_t] A^{\top} (\Sigma_y + A \bb{V}[x \mid x_t] A^{\top})^{-1}\bigl(y - \mathcal{A}(\bb{E}[x \mid x_t]) \bigr),
\end{equation}
where $A$ denotes the Jacobian of $\mathcal{A}$ evaluated at the conditional mean $\bb{E}[x \mid x_t]$. Since the covariance matrix $\bb{V}[x \mid x_t]$ cannot be explicitly stored in high-dimensional settings, the inverse-vector product of \Eqref{eq:MMPS_approx} is computed by solving the corresponding linear system using iterative methods such as GMRES \citep{GMRES}, which only require implicit matrix-vector products. These matrix-vector products are obtained through automatic differentiation, notably using the relation between the first and second moments
\begin{equation} \label{eq:link_first_second_moments}
    \bb{V}[x\mid x_t] = \alpha_{t}^{-1}\sigma_{t}^{2} \nabla_{x_{t}}^{\top} \bb{E}[x \mid x_t]. 
\end{equation}
As with DPS, MMPS can produce samples that are consistent with the observations. However, since it was originally designed for linear forward models, it can become strongly biased and poorly calibrated when the observation operator $\mathcal{A}$ is non-linear.


    
    
    
    
        

        
        
        
        
        

        
        
        

        

    

\subsection{Ensemble Kalman Diffusion Guidance (EnKG) \citep{EnKG}}
    When the observation operator $\mathcal{A}$ is non-differentiable, the likelihood score cannot be approximated by automatic differentiation, as done in DPS and MMPS. The Ensemble Kalman Guidance algorithm (EnKG) addresses this issue by estimating it from an ensemble of particles $\{x_{t}^{(i)} \}_{i=1}^{N}$:
\begin{equation} \label{eq:EnKG_approx}
    \nabla_{x_{t}^{(i)}} \log p(y \mid x_{t}^{(i)}) \approx \frac{1}{N} \sum_{j=1}^{N} \langle y^{(j)} - \overline{y}, \Sigma_{y}^{-1} (y - y^{(i)}) \rangle \left(x^{(j)}_{t} - \overline{x}_{t} \right),
\end{equation}
where $\overline{x}_{t}$ denotes the ensemble mean of $\{x_{t}^{(i)} \}_{i=1}^{N}$, $y^{(i)}$ the observation obtained by integrating \Eqref{eq:generative_SDE} up to $t=0$ from $x_{t}^{(i)}$ and applying $\mathcal{A}$, and $\overline{y}$ the mean of $\{y^{(i)} \}_{i=1}^{N}$. This method can be applied on complex scientific problems where the gradient is unavailable, as the Navier-Stokes problem of  \citet{InverseBench}. However, since it is specifically designed to sample MAP solutions, it does not aim to recover the full posterior.

\subsection{Gradient Free Meta Flow Maps (MFM-GF) \cite{MFM-GF}}
Rather than approximating the score of the likelihood through assumptions on the denoising posterior $p(x\mid x_t)$, recent flow-map-based methods \citep{DiamondMaps, MFM-GF} estimate the conditional expectation in \Eqref{eq:likelihood_intractable} by Monte Carlo (MC) using a map $\Phi$ that efficiently generates samples from $p(x\mid x_t)$ in a single function evaluation, avoiding the repeated denoiser evaluations required to solve the generative SDE given in \Eqref{eq:generative_SDE}:
\begin{equation} \label{eq:stochastic_flow_maps}
     x = \Phi(t, x_{t}, \varepsilon), \qquad \varepsilon \sim \mathcal{N}(0,I).
\end{equation}
When the observation operator $\mathcal{A}$ is differentiable, the likelihood score can be estimated from $N$ Monte Carlo samples as \citep{MFM-GF}
\begin{equation} \label{eq:MFM_gradient_score}
     \nabla_{x_{t}} \log p(y \mid x_{t}) \approx \nabla_{x_{t}} \log \left(\frac{1}{N} \sum_{i=1}^{N} p(y \mid \Phi(t, x_t, \varepsilon^{(i)}) \right), \qquad \varepsilon^{(i)} \sim \mathcal{N}(0,I).
\end{equation}
Furthermore, when $\mathcal{A}$ is non-differentiable, a gradient-free estimator of posterior score can instead be obtained from the samples \citep{MFM-GF}
\begin{equation} \label{eq:MFM_simulation_score}
     \nabla_{x_{t}} \log p(x_t \mid y) \approx \sigma_t^{-2} \left( \alpha_t \frac{\sum_{i=1}^{N} x^{(i)} p(y \mid x^{(i)})}{\sum_{i=1}^{N}p(y \mid x^{(i)})} - x_t\right),
\end{equation}
where $x^{(i)}$ are the samples generated by the stochastic flow maps. In practice, during the experiment on the latent problem, we found that the number of samples $N$ required for the gradient-free method to perform reliably was prohibitively large. For this reason, the method does not appear in Table \ref{tab:method_comparison}, although discussed in Section \ref{section: related work}.


    
    
    
    

        
            
            

            

        
        
        

        

    

\subsection{Twisted Diffusion Sampler (TDS) \citep{TDS}}
Twisted Diffusion Sampler (TDS) formulates posterior sampling as a sequential Monte Carlo problem \citep{DoucetSMC}. The posterior is represented by a weighted ensemble of particles, obtained through successive sampling, weighting, and resampling steps.

More precisely, the particles $\{x_{t}^{(i)}\}_{i=1}^{N}$ are first propagated to the next noise level using the likelihood score approximation of DPS (\Eqref{eq:DPS_approx}), and subsequently weighted according to
\begin{equation} \label{eq:TDS_weights}
    w^{(i)} \propto \frac{p(x_{s}^{(i)} \mid x_{t}^{(i)}) \times p(y \mid \bb{E}[x \mid x_{s}^{(i)}])}{p(x_{s}^{(i)} \mid x_{t}^{(i)}, y) \times p(y \mid \bb{E}[x \mid x_{t}^{(i)}])},
\end{equation}
where $x_{s}^{(i)}$ denotes the particle obtained by integrating \Eqref{eq:generative_SDE} from $t$ to $s$ with an Euler-Maruyama step initialized at $x_{t}^{(i)}$, $p(x_{s}^{(i)} \mid x_{t}^{(i)})$ the associated probability given by
\begin{equation} \label{eq:TDS_transition_law}
    p(x_{s}^{(i)} \mid x_{t}^{(i)}) = \mathcal{N}\bigl(x_{s}^{(i)} \mid x_{t}^{(i)} + (s-t)[f_{t}x_{t}^{(i)} - g_{t}^{2} \nabla_{x_{t}^{(i)}} \log p_{t}(x_{t}^{(i)})], (t-s)g_{t}^{2}I \bigr),
\end{equation}
and $p(x_{s}^{(i)} \mid x_{t}^{(i)}, y)$ the associated conditional probability computed using the approximated posterior score instead of the prior score in \Eqref{eq:TDS_transition_law}. The particles are then resampled according to these weights, and the procedure is iteratively repeated until $s=0$.

TDS is asymptotically exact in the limit of infinitely many particles and integration steps. However, like other SMC methods, it suffers from the curse of dimensionality and may require a large number of particles in high-dimensional settings.

\subsection{Decoupled Annealing Posterior Sampling (DAPS) \citep{DAPS}}
To improve performance on non-linear problems, the Decoupled Annealing Posterior Sampling algorithm (DAPS) decouples the different time steps involved when solving \Eqref{eq:generative_SDE}. 

More precisely, given a sample $x_{t}$ at time $t \in ]0,1]$, DAPS first samples from the denoising posterior $p(x \mid x_{t})$ by integrating \Eqref{eq:generative_SDE} up to $t=0$. The resulting $x$ is then corrected using Langevin dynamics based on the observation
\begin{equation} \label{eq:DAPS_Langevin}
     x^{(j+1)}  =  x^{(j)} + \eta_{t} \left ( \nabla_{x^{(j)}} \log p(x^{(j)} \mid x_{t}) + \nabla_{x^{(j)}} \log p(y \mid x^{(j)})\right) + \sqrt{2\eta_{t}} \varepsilon^{(j)}.
\end{equation}
The likelihood score of \Eqref{eq:DAPS_Langevin} is computed analytically from \Eqref{eq:forward_model_baselines}, while the score of prior relies on a Gaussian assumption
\begin{equation} \label{eq:DAPS_prior_approximation}
     p(x \mid x_t) \approx \mathcal{N}(\bb{E}[x \mid x_t], r_{t}^{2}I),
\end{equation}
where the variance $r_{t}^{2}$ is an hyperparameter specified using heuristics. After $N$ iterations of \Eqref{eq:DAPS_Langevin}, the resulting sample $x^{(N)}$ can be considered as a sample from the conditional denoising posterior $p(x \mid x_{t}, y)$ and  be propagated to any time $s < t$ using the perturbation kernel
\begin{equation} \label{eq:DAPS_proposition}
     x_{s} \sim \mathcal{N}(\alpha_{s} x^{(N)}, \sigma_{s}^{2}I) = p(x_{s} \mid x^{(N)}).
\end{equation}

\subsection{Plug-and-Play Diffusion Models (PnP-DM) \citep{PnP-DM}}
Following a similar principle as DAPS, Plug-and-Play Diffusion Models (PnP-DM) uses Langevin dynamics to update an auxiliary variable coupled to the variable of interest.

More precisely, an auxiliary variable $z$ is initialized from $\mathcal{N}(0,I)$ and updated using $N$ iterations of a Langevin dynamics to incorporate the observation $y$ while remaining close to its initial state $z^{(0)}$. The resulting $z^{(N)}$ is then scaled by a coefficient $\alpha_{s}$ associated with a time $s\in]0,1]$, yielding an $x_s$ that serves as the initial state for solving \Eqref{eq:generative_SDE} from $t=s$ to $t=0$. The resulting $x$ can then be used to initialize a new Langevin process, and the procedure is repeated for successive time steps.


    
    
    
    
        

        


        
            
            
            
    

            
        
        



        

    

\subsection{Blade\citep{BLADE}}
Blabe shares exactly the same algorithmic structure as PnP-DM, namely a split Gibbs sampler with an auxiliary variable $z$. However, it uses a particle-based approximation of the likelihood score to perform the Langevin updates.

More precisely, given an ensemble of denoised particles $\{z^{(i)} \}_{i=1}^{N}$ obtained by integrating \Eqref{eq:generative_SDE} up to $t=0$ (the prior step), the likelihood score is estimated as
\begin{equation} \label{eq:Blade_approx}
    \nabla_{z^{(i)}} \log p(y \mid z^{(i)}) \approx - \frac{1}{\tilde \sigma_{y}^{2}}\frac{1}{N} \sum_{j=1}^{N} \langle y^{(j)} - \overline{y}, y^{(i)} - y \rangle \left(z^{(j)} - \overline{z} \right),
\end{equation}
where $\overline{z}$ denotes the ensemble mean of $\{z^{(i)} \}_{i=1}^{N}$, $N$ the number of paticles, $y^{(i)}$ the observation obtained by applying the forward model to $z^{(i)}$, $\overline{y}$ the mean of $\{y^{(i)} \}_{i=1}^{N}$, and $\tilde \sigma_{y}$ an hyperparameter that must be tuned to achieve calibration.


    
    
    
    
        

        


        
            
            
            
    

            
        
        



        

    

\end{document}